\documentclass[mnsc,nonblindrev]{informs3noheader}

\usepackage{mathtools,bm,booktabs,threeparttable,float}
\usepackage{algorithm,algpseudocode}
\algrenewcommand\algorithmicrequire{\textbf{Input}}
\algrenewcommand\algorithmicensure{\textbf{Output}}
\usepackage{xcolor}
\usepackage[most]{tcolorbox}
\definecolor{promptbackground}{HTML}{EEF4FA}
\definecolor{promptborder}{HTML}{D7E1EA}
\definecolor{promptheading}{HTML}{17365D}
\newtcolorbox{llmprompt}[1]{title={#1},
  colback=promptbackground,colframe=promptborder,colbacktitle=promptborder,
  coltitle=promptheading,fonttitle=\bfseries,fontupper=\small,
  left=7pt,right=7pt,top=5pt,bottom=5pt}
\definecolor{MyDarkBlue}{RGB}{158,0,0}
\usepackage[colorlinks=true,citecolor=MyDarkBlue,urlcolor=MyDarkBlue,linkcolor=MyDarkBlue]{hyperref}
\EquationsNumberedThrough
\TheoremsNumberedThrough
\MANUSCRIPTNO{}

\usepackage{natbib}
 \bibpunct[, ]{(}{)}{,}{a}{}{,}%
 \def\bibfont{\footnotesize}%

\newcommand{\E}{\mathbb{E}}
\newcommand{\Var}{\operatorname{Var}}
\newcommand{\se}{\operatorname{se}}
\newcommand{\btheta}{\bm{\theta}}

\begin{document}
\raggedbottom
\setlength{\intextsep}{14pt plus 4pt minus 2pt}
\setlength{\textfloatsep}{14pt plus 4pt minus 2pt}
\setlength{\floatsep}{14pt plus 4pt minus 2pt}
\hypersetup{pdftitle={From LLM Simulations to Targeting Decisions: Cross-Group Calibration}}

\RUNAUTHOR{Peng et al.}
\RUNTITLE{Cross-Group Calibration}

\TITLE{From LLM Simulations to Targeting Decisions: Cross-Group Calibration}

\ARTICLEAUTHORS{%
\AUTHOR{Zhenkang Peng}
\AFF{East China University of Science and Technology, \EMAIL{zhenkang\_peng@ecust.edu.cn}}

\AUTHOR{Ying Rong}
\AFF{Shanghai Jiao Tong University, \EMAIL{yrong@sjtu.edu.cn}}

\AUTHOR{Renyu (Philip) Zhang}
\AFF{The Chinese University of Hong Kong, \EMAIL{philipzhang@cuhk.edu.hk}}
} 

\ABSTRACT{A firm runs a single randomized experiment to decide which customer groups to target with an intervention. With few participants per group, it may pass over profitable opportunities. Large language models (LLMs) can predict responses under treatment and control at low cost, but their predictions may systematically misstate the gains from deployment.  We develop Cross-Group Calibration (CGC), which pools differences between participants' observed outcomes and the LLM's predictions under their assigned conditions. CGC uses customer and group characteristics to correct each group's predicted treatment effect. The firm targets a group when its corrected estimate exceeds the minimum worthwhile effect after accounting for uncertainty. Under linear calibration, we prove that CGC earns a higher total targeting reward than within-group calibration with probability approaching one as the number of groups grows, even when the experimental sample size per group stays fixed. This result holds when groups with the same observed characteristics need sufficiently similar corrections and the firm obtains enough paired LLM predictions for each group. We also derive a lower bound on the expected reward gain for a fixed number of groups. In Expedia's randomized hotel-ranking experiment, we prompt \texttt{gpt-6-luna} and \texttt{DeepSeek-V3.1} to predict first-listed hotel bookings under personalized and random rankings. With 30 labeled searches in each of 18 groups, linear CGC captures about 11\% of the optimal targeting reward estimated from the full experiment with either LLM. Within-group calibration and decisions based on experimental outcomes alone each capture about 1\%. In simulations with few participants per group, pooling prediction errors improves targeting even when the firm’s own model correctly describes how average customer outcomes vary with treatment and customer characteristics. Managers can share evidence across markets with different treatment effects when the LLM makes similar prediction errors. Pooling is especially valuable when noisy experimental outcomes would otherwise leave managers too uncertain to target a profitable group.
}

\maketitle

\section{Introduction}

The value of a managerial intervention depends on where and to whom it is applied. Targeting can determine whether an intervention is economically worthwhile: benefits that fail to cover costs under broad implementation may exceed them within selected groups. In the national Job Corps evaluation, for example, the training program’s social benefits fell short of its costs overall but exceeded costs for participants aged 20–24 \citep{SchochetBurghardtMcConnell2008-AER}. In retail operations, allowing merchants to override automated inventory recommendations reduced profitability by 5.77\% overall but increased profitability for products in the growth stage of their life cycle \citep{KesavanKushwaha2020-MS}. Even an intervention that improves its intended outcome on average can be economically unattractive for some groups. A hotel loyalty promotion increased stays on average, yet the estimated incremental business from one segment of infrequent customers was insufficient to justify offering them rewards \citep{DaljordMelaRoosSprigg2023-mksc}. Across these settings, the managerial task is to identify the groups for which an intervention’s incremental benefits justify its costs.

Realizing these gains requires learning how an intervention’s incremental effects vary across groups. Yet finer targeting places greater demands on experimental evidence. With a fixed sample, distinguishing more customer segments, product categories, or locations can leave individual groups with too few observations to separate economically meaningful effects from sampling noise. Expanding the sample can be costly and time-consuming, particularly when interventions must be delivered offline. In the catalog setting discussed by \citet{SimesterTimoshenkoZoumpoulis2025-MS}, designing and implementing a single experiment and observing its outcomes take at least four months. These constraints have direct consequences for targeting decisions. A cautious targeting rule may withhold an intervention from groups for which it would be profitable, whereas acting on favorable but noisy estimates may extend it to groups whose benefits do not cover its costs. Additional information that complements limited experimental evidence may therefore help firms distinguish profitable opportunities from costly mistakes. In emergency facility location, for example,
\citet{ChanLiuStephenson2026} show that supplementing scarce data on
major trauma incidents with records of less severe cases can improve
the expected coverage of major incidents.

Large language models (LLMs) offer a potential source of such supplementary information. By describing populations and interventions in prompts, researchers can generate simulated responses under different policy conditions without recruiting additional participants. Recent studies have used LLMs to elicit consumer preferences \citep{BrandIsraeliNgwe2023using} and to act as participants in behavioral experiments involving inventory and other operational decisions \citep{ChenKirshnerOvchinnikovAndiappanJenkin2025-MSOM}. 
More directly, \citet{AshokkumarHewittGhezaeWiller2026-Nature} find that LLM-generated predictions are strongly correlated with experimentally estimated human treatment effects across 70 survey experiments, although they systematically overestimate effect sizes. This correspondence is encouraging, but high correlation alone is insufficient to guide profitable targeting. Even a model that ranks treatment effects correctly can overstate their magnitudes, prompting firms to target groups whose actual benefits fall below intervention costs. Averaging additional LLM responses can reduce query noise without eliminating systematic discrepancies between simulated and human behavior. Combining synthetic responses with evidence from actual interventions may help correct these discrepancies and improve targeting decisions. This motivates our central question: how can a firm combine limited human evidence across population groups within a randomized experiment to calibrate LLM-generated responses and improve targeting decisions?

A natural starting point is to apply prediction-powered inference (PPI) separately within each group \citep{AngelopoulosBatesFannjiangJordanZrnic2023-Science}. We refer to this within-group adaptation as Within-Group Calibration (WGC). This approach compares observed human outcomes with LLM predictions under the same conditions and uses the average discrepancies under treatment and control to correct the LLM-predicted treatment effect. A firm could then target groups whose lower confidence bounds exceed the minimum worthwhile effect. These bounds account for both uncertainty in the average LLM predictions and uncertainty in the corrections estimated from human observations. Additional LLM queries can reduce simulation noise, but each group's correction still relies on its limited human observations. If the discrepancies between predicted and actual outcomes vary substantially across these observations, uncertainty in the correction may leave the confidence interval too wide to identify groups for which the intervention is economically attractive.

To estimate these corrections more reliably, we develop Cross-Group Calibration (CGC), which shares human experimental evidence across groups. The method builds on the idea that LLM prediction errors may follow common patterns across groups, even when their treatment effects differ. By comparing LLM predictions with observed human responses across groups, CGC learns when and by how much the model overpredicts or underpredicts outcomes. It uses this evidence to estimate a shared correction function
$\widehat h(d,x,z)$ for the mean prediction error (observed outcome
minus LLM prediction) at treatment status $d$, customer characteristics
$x$, and group characteristics $z$. For each of the $J$ target customers
in group $k$, CGC evaluates this function under both assignments at the
same customer characteristics $X_{k,j}^{\rm new}$ and group
characteristics $Z_k$. Equation~\ref{eq:CGC-intro-bound} summarizes
how the resulting corrections enter the targeting decision. 
\begin{equation}
\widehat{\tau}_k^{\mathrm{lb\text{-}CGC}}
=
\underbrace{\widehat{\tau}_k^{\mathrm{LLM}}}_{
  \substack{
    \text{initial effect estimate}\\
    \text{from LLM responses}
  }
}
+
\underbrace{
  \frac{1}{J}\sum_{j=1}^{J}
  \bigl[
    \widehat h(1,X_{k,j}^{\rm new},Z_k)
    - \widehat h(0,X_{k,j}^{\rm new},Z_k)
  \bigr]
}_{
  \substack{
    \text{correction for group }k\\
    \text{learned from pooled human data}
  }
}
-
\underbrace{
  z_{1-\alpha/2}\,\widehat{\mathrm{se}}_k^{\text{CGC}}
}_{
  \substack{
    \text{uncertainty in the corrected}\\
    \text{mean and calibration}
  }
}.
\label{eq:CGC-intro-bound}
\end{equation}
In Equation~\ref{eq:CGC-intro-bound}, the LLM provides an initial estimate of the treatment effect, and the correction adjusts this estimate using the error patterns learned from pooled human evidence. Although the correction function is estimated jointly using data from all groups, the correction in the second term depends on each group’s characteristics. The standard error $\widehat{\mathrm{se}}_k^{\rm CGC}$ in the final term accounts for two sources of uncertainty. Drawing new target customers and querying the LLM again can change the group estimate even with the fitted function held fixed. Drawing a new sample of experimental participants can also change the fitted function and hence the correction applied to the group. The firm targets a group when the resulting lower bound exceeds the minimum worthwhile effect.  By learning the correction function jointly, CGC allows a group with few human observations to draw on evidence from other groups. A related idea arises in inventory management, where
\citet{FengLiShanthikumar2026} develop a co-learning approach that
combines limited demand data from related newsvendor systems to
determine how much each system should order.

This opportunity to share evidence is particularly relevant when firms make targeting decisions across many customer segments. Salesforce, for example, reports creating more than 550 segments for its own marketing operations \citep{Salesforce2024MarketingAutomation}. Suppose that an LLM overstates responses to promotional messages among customers with little prior engagement across several industries and locations. With few observations in any one segment, it may be difficult to determine how much of the observed discrepancy reflects systematic overprediction and how much reflects the particular customers sampled. By combining human observations across these segments, CGC can identify the recurring error more clearly and estimate the correction more reliably. Sharing evidence can therefore reduce the sampling variability of the group-specific correction in the second term of Equation~\ref{eq:CGC-intro-bound}, even when each group’s sample remains small.

CGC and WGC therefore involve a tradeoff between bias and sampling variability. WGC estimates each group’s correction from its own human observations, yielding unbiased treatment-effect estimates under the sampling assumptions but potentially substantial variability when those observations are scarce. CGC can reduce this variability by sharing evidence across groups, although it may introduce bias when the chosen functional form of the shared calibration does not adequately capture a group’s prediction errors. For the firm, the relevant criterion is the expected total profit generated by its targeting decisions: a noisy, unbiased estimate can lead to a costly decision, whereas a biased but more stable estimate can correctly identify whether an intervention is worthwhile. A similar focus on the payoff from decisions under limited data
motivates work on operational data analytics for inventory decisions
with demand covariates \citep{feng2025contextual} and for joint
pricing and ordering decisions
\citep{chu2025solving}. In our setting, the firm uses experimental
outcomes and LLM predictions to decide which customer groups to target,
and we evaluate those decisions by their total targeting reward. This tradeoff is particularly relevant in the small-data, large-scale regime, where a firm faces many decisions but has limited observations to support each one \citep{GuptaRusmevichientong2021-MS,GuptaKallus2022-MS,PengLiRongLuoMaZhao2026-MSOM}. Sharing evidence need not improve every group's decision to benefit the firm overall. CGC can increase total profit when the gains from avoiding targeting mistakes driven by sampling noise outweigh the losses from additional mistakes caused by bias introduced by the shared calibration.

We use theoretical analysis and numerical studies to examine when CGC improves targeting. In each comparison, we hold the number of participants per group fixed, as a firm might when it sets a recruitment target for each market before conducting a survey or field experiment. We establish two theoretical results on the value of pooling under linear calibration. First, we derive a threshold for how much the correction to the LLM’s predicted treatment effect can vary among groups with the same observed characteristics. If this variation falls below the threshold, we prove that CGC earns a higher total targeting reward than WGC with probability approaching one as the number of groups grows. This result requires enough paired LLM predictions per group, but their number can remain fixed as the firm adds groups. Second, for a fixed number of groups, we derive a lower bound on CGC’s expected reward gain over WGC. The bound accounts for the bias that pooling can leave in individual groups and for uncertainty in both the fitted correction and each group’s average LLM-predicted treatment effect.

We examine the practical value of pooling in Expedia’s randomized hotel-ranking experiment by asking which of 18 search groups should receive a personalized ranking. For each group, we prompt \texttt{gpt-6-luna} and \texttt{DeepSeek-V3.1} with a description of the traveler’s search, including the length of stay, the time until check-in, and whether children are traveling. Given the same search characteristics, we ask each model to predict the probability that the traveler books the first-listed hotel under Expedia’s personalized ranking and under a random ordering. For each labeled search, we compare the model’s prediction under the ranking actually shown with whether the traveler booked that hotel. WGC and CGC use these same prediction errors to estimate their corrections. We compare each method’s targeting reward with the optimal targeting reward the firm could achieve if it had access to the full experimental data. With just 30 labeled searches per group, linear CGC already captures about 11\% of this reward with either LLM, compared with about 1\% for WGC and for decisions based on the experimental outcomes alone.

We then use simulations to examine when CGC’s targeting advantage persists. CGC earns the highest average share of the available targeting reward in every setting we study with few experimental participants per group. This gain arises even when the firm’s model for human outcomes already accounts for all the customer characteristics that determine the mean response. By drawing on other groups, CGC can estimate a recurring LLM prediction error more precisely than any one group’s data allow. CGC performs best when LLM responses are relatively stable and groups with similar characteristics need similar corrections. When human outcomes are noisy, CGC can retain its lead even as the experimental sample in each group grows.

In the remainder of the paper, Section~\ref{sec:lit} reviews the related literature. Section~\ref{sec:calibrated-rollout} presents the targeting problem and the two calibration methods, and Section~\ref{sec:cgc-performance} establishes when CGC earns a higher targeting reward than WGC. Section~\ref{sec:benchmarks-metrics} introduces the benchmarks and performance measures used in the Expedia study (Section~\ref{sec:expedia-scenario18}) and the simulations (Section~\ref{sec:synthetic-linear}). All proofs appear in Appendix~\ref{app:cgc-proofs}.

\section{Literature Review}\label{sec:lit}

Our study builds on three streams of related literature: (a) targeting decisions with limited experimental data, (b) learning from LLM-simulated responses, and (c) prediction-assisted inference and calibration.

\subsection{Targeting Decisions with Limited Experimental Data} \label{sec:targeting_decisions_with_limited_experimental_data}

Optimizing personalized decisions with limited data has received considerable attention in the economics and business literature. \citet{Manski2004} evaluates rules for assigning treatment from finite experimental samples by the welfare those rules deliver. In marketing, this criterion directs attention to the value of changing a customer's behavior. In two field experiments, \citet{Ascarza2018} finds that the customers most likely to leave need not be the ones most responsive to a retention offer. Even among customers who are equally responsive, the value of retaining them can differ. \citet{LemmensGupta2020} incorporate the incremental profit at stake into the cost of targeting errors. Related work also accounts for the value of deployment when designing the experiment. \citet{FeitBerman2019} choose a test size that balances losses from exposing customers to the inferior treatment during the test against losses from deploying it afterward. Turning to the decision after an experiment, \citet{Ni2025Switchback}
uses worst-case regret to decide whether a platform should adopt a
change tested in a switchback experiment. We study a setting in which
the firm can adopt the intervention selectively and can use LLM
predictions to supplement the experimental evidence for each group. 

When observations are scarce, pooling data across related problems can improve decisions. In retail operations, demand models can share some coefficients across products while estimating others for individual products or clusters \citep{CohenZhangJiao2022}. \citet{PengLiRongLuoMaZhao2026-MSOM} combine forecasts from models fitted at different levels of aggregation to improve replenishment decisions. More generally, \citet{GuptaKallus2022-MS} show that a decision maker can learn how much to pool as the number of optimization problems grows, even when the data per problem remain limited. In marketing, \citet{ZantedeschiFeitBradlow2017} pool evidence from small randomized holdout samples across advertising campaigns to estimate customer responses to catalogs and email. \citet{HuangAscarzaIsraeli2026} use customer and intervention characteristics from past experiments to predict the incremental effect of an untested promotion. In a related treatment rollout setting, \citet{PengLiRongZhang2025} shrink experimental treatment-effect estimates toward their cross-experiment average to select policies for rollout. These studies pool data, forecasts, or treatment-effect estimates across related problems. We contribute to this literature by pooling the LLM's prediction errors across customer groups instead. A single calibration function, learned from all experimental observations, then informs the rollout decision for each group.


\subsection{Learning from LLM-Simulated Responses} \label{sec:learning_from_simulated_decisions}

How well synthetic responses represent real people depends on what the firm wants to measure. In experiments on inventory and other managerial decisions, ChatGPT reproduces familiar human biases in some tasks and departs from them in others \citep{ChenKirshnerOvchinnikovAndiappanJenkin2025-MSOM}. In conjoint studies, fine-tuning on human choices improves estimates of average willingness to pay for new features in the same category and population. It does little to improve the estimated differences between demographic groups \citep{BrandIsraeliNgwe2023using}. Targeting depends on exactly these group differences. Real human data can enter the analysis in several ways. \citet{ManningHorton2026} build LLM agents from human play in a small set of games and use the agents to predict behavior in new games. \citet{WangZhangZhang2026} use real human choices to calibrate synthetic data from LLM simulations for consumer preference estimation. \citet{LuWangZhangZhang2026} treat LLM outputs as features for predicting human responses, not as proxies for them. \citet{LengSangAgarwal2026} use aggregate human benchmarks to learn weights on outputs from different prompts, personas, or model versions. An LLM can also represent the intervention itself. \citet{EllicksonEtAl2026} link embeddings of marketing messages to historical evidence on their effectiveness to predict the effects of new messages. In our setting, the LLM predicts how each customer would respond under each treatment assignment. The firm has a small sample of randomized observations in each group it considers targeting.

Decision quality provides a distinct test for the validity of LLM simulations. Using archived human experiments, \citet{AshokkumarHewittGhezaeWiller2026-Nature} study how LLM forecasts can supplement small human pilots and help researchers select promising interventions. For assortment, pricing, and inventory decisions, \citet{BaekChenChiMa2026} show that the distance between simulated and observed distributions can be a poor guide to the value of the resulting policy. In a simulation of product-concept testing, \citet{LawalEtAl2026} use a small simulated validation panel to correct synthetic purchase probabilities and improve concept selection. For a personalized targeting decision, the prediction error that matters is one that reverses the decision for a customer group. This happens when the predicted and true treatment effects fall on opposite sides of the minimum worthwhile effect. CGC calibrates the LLM predictions to reduce such reversals.


\subsection{Prediction-Assisted Inference and Calibration}

Prediction-powered inference (PPI) uses observed outcomes to correct estimates based on model predictions \citep{AngelopoulosBatesFannjiangJordanZrnic2023-Science}. The WGC approach applies this principle separately within each group's treatment and control arms. Other methods tune the weight placed on predictions \citep{AngelopoulosDuchiZrnic2026} or use AI predictions as covariates to improve precision in randomized experiments \citep{ArbourEtAl2026}. \citet{YeZhaoWang2025} split a small human sample between fine-tuning an LLM and applying the PPI correction. Because the correction removes the average error, they fine-tune to minimize the variance of prediction errors rather than their mean squared error. \citet{LuWangZhangZhang2026} build an orthogonal moment estimator that allows a flexible relationship between LLM outputs and human responses. When human responses are collected for a random subsample, this estimator is at least as efficient as both human-only and PPI-based estimators. For targeting, \citet{LengDimmery2024} calibrate model-based treatment-effect estimates to subgroup differences in means from a randomized experiment. A related approach to estimating many means first debiases predictions within each task, then shrinks the estimates toward prediction-based targets to minimize the estimated squared-error risk \citep{LiIgnatiadis2025}. \citet{PerssonEtAl2026} identify conditions under which LLM responses serve as surrogate outcomes and a calibration learned from past experiments carries over to a new intervention. Calibration can also inform how a decision accounts for uncertainty.
\citet{ZhaoJiangQi2026} use conformal scores to quantify uncertainty
around a fixed predictor and incorporate it into operational decisions. CGC differs from WGC and from calibrations transported from past experiments. It learns one calibration function from the human data of all groups facing the current rollout decision. The calibrated LLM predictions then determine which groups to target. Pooling stabilizes a noisy local correction, but the shared model can miss errors specific to one group. Section~\ref{sec:cgc-performance} gives conditions under which this tradeoff favors CGC over WGC in the expected rollout value.


\section{Calibrating LLM Predictions for Targeting Decisions}
\label{sec:calibrated-rollout}

We consider a firm that runs a single randomized experiment, stratified by its $K$ customer groups, to decide which groups to target with an intervention. The firm supplements the experiment with LLM predictions and uses the experimental outcomes to calibrate them. Section~\ref{subsec:targeting-problem} formulates the targeting problem, and Section~\ref{subsec:calibration-methods} introduces the two calibration methods, Within-Group Calibration (WGC) and Cross-Group Calibration (CGC). Sections~\ref{subsec:linear-calibration} and~\ref{subsec:nonlinear-calibration} present linear and nonlinear specifications for both methods.

\subsection{The Targeting Problem}
\label{subsec:targeting-problem}

Let $\mathcal K=\{1,\ldots,K\}$ denote the set of customer groups in the firm's randomized experiment. For customer $i$ in group $k\in\mathcal K$, let $Y_{k,i}(1)$ and $Y_{k,i}(0)$ denote the potential outcomes under treatment and control, respectively. The firm considers the intervention worthwhile for a group if its average treatment effect exceeds the minimum worthwhile effect $\tau_{\min}$. The average treatment effect in group $k$ and the net gain from targeting that group are
\[
    \tau_k = \E[Y_{k,i}(1)-Y_{k,i}(0)\mid k],
    \qquad
    \Delta_k = \tau_k-\tau_{\min}.
\]

Let $A_k=1$ if the firm targets group $k$ and $A_k=0$ otherwise. The vector $\mathcal A=(A_k)_{k=1}^K$ collects the firm's targeting decisions. Let $w_k\geq 0$ denote the weight assigned to group $k$, with $\sum_{k=1}^K w_k=1$. For example, $w_k$ may represent the group's share of the target population. The firm seeks to maximize its targeting reward, defined as the weighted sum of the net gains from the groups it targets,
\[
    \Pi_K(\mathcal A)=\sum_{k=1}^K w_k\Delta_k A_k.
\]

If the firm knew the true treatment effects, it could maximize its reward by targeting every group with a positive net gain. Let $\mathcal A^*=(A_k^*)_{k=1}^K$ denote this oracle decision, where $A_k^*=1$ if $\tau_k>\tau_{\min}$ and $A_k^*=0$ otherwise. The resulting oracle reward is
\[
    \Pi_K(\mathcal A^*)
    =\sum_{k=1}^K w_k\Delta_k A_k^*
    =\sum_{k=1}^K w_k\Delta_k^+,
    \qquad
    \Delta_k^+=\max\{\Delta_k,0\}.
\]
We use the oracle reward $\Pi_K(\mathcal A^*)$ as a benchmark for evaluating WGC and CGC. In practice, the firm observes each experimental participant's outcome only under the assigned condition. Let $N_k$ denote the number of participants in group $k$. Within each group, the firm randomly assigns each participant to treatment ($D_{k,i}=1$) or control ($D_{k,i}=0$) with equal probability. Under the stable unit treatment value assumption, the observed outcome is
\[
    Y_{k,i} = D_{k,i}Y_{k,i}(1)+(1-D_{k,i})Y_{k,i}(0).
\]
Let $X_{k,i}$ denote customer $i$'s pretreatment characteristics and  $Z_k$ the characteristics of group $k$ known before randomization. The experiment thus provides a labeled sample $\mathcal D_k=\{(Y_{k,i},D_{k,i},X_{k,i})\}_{i=1}^{N_k}$ for each group. Within group $k$, the firm can estimate $\tau_k$ as the difference in average outcomes between participants assigned to treatment and those assigned to control. When $N_k$ is small, this estimate may be too imprecise to tell whether $\tau_k$ exceeds the minimum worthwhile effect $\tau_{\min}$.

\subsection{Within-Group and Cross-Group Calibration}
\label{subsec:calibration-methods}

The firm can supplement the experimental data by asking the LLM to predict how customers would respond with and without the intervention. For each group $k$, the firm observes the pretreatment characteristics $X^{\rm new}_{k,j}$ of $J\geq 2$ target customers drawn from the same population as the experimental participants in that group.

For each target customer $j$ in group $k$, the firm gives the LLM the same customer characteristics $X^{\rm new}_{k,j}$ and group information $Z_k$ and asks it to predict the outcome twice, once under treatment and once under control. Let \[\widetilde Y_{k,j}(d)=\operatorname{LLM}(X^{\rm new}_{k,j},d,Z_k)\] denote the predicted outcome under assignment $d$, where $d=1$ denotes treatment and $d=0$ denotes control. We define the
\emph{LLM contrast} for this customer as
\[
 U_{k,j}=\widetilde Y_{k,j}(1)-\widetilde Y_{k,j}(0).
\]
This paired difference is the LLM's predicted treatment effect for
customer $j$. Averaging the contrasts over the $J$ target customers
gives the LLM's estimate of the treatment effect in group $k$. When the prediction pairs are independent across target customers, this estimate and its estimated sampling variance are
\begin{equation}
    \widehat{\tau}_k^{\rm LLM}
    = \frac{1}{J}\sum_{j=1}^J U_{k,j},
    \qquad
    \widehat V_k^{\rm LLM}
    = \frac{s_k^2(\{U_{k,j}\}_{j=1}^J)}{J},
    \label{eq:target-contrast}
\end{equation}
where $s_k^2(\cdot)$ denotes the sample variance of the $J$ values in its argument, computed with divisor $J-1$.

Increasing $J$ reduces sampling variability, but the LLM's average prediction may still systematically overstate or understate $\tau_k$. For example, suppose the LLM overpredicts the purchase rate in group $k$ by five percentage points under treatment and by two percentage points under control. Its predicted treatment effect is then three percentage points too high. To estimate the correction, the firm turns to the participants in its randomized experiment.  For each experimental participant $i$ in group $k$, the firm obtains the LLM's prediction under that participant's actual assignment, $\widetilde Y_{k,i}=\operatorname{LLM}(X_{k,i},D_{k,i},Z_k)$. Since the firm observes $Y_{k,i}$ under the same assignment, it can compute the prediction error \[R_{k,i}=Y_{k,i}-\widetilde Y_{k,i}.\]

Because assignment is randomized and target customers come from the same population as the experimental participants,
\begin{equation}
    \tau_k
    = \E[U_{k,j}\mid k]
      + \E[R_{k,i}\mid D_{k,i}=1,k]
      - \E[R_{k,i}\mid D_{k,i}=0,k].
    \label{eq:correction-identity}
\end{equation}
The LLM's mean predicted effect therefore differs from $\tau_k$ by the difference between the mean prediction errors under treatment and control. Adding an estimate of this difference to $\widehat\tau_k^{\rm LLM}$ corrects the LLM's treatment-effect bias in group $k$, $\E[U_{k,j}\mid k]-\tau_k$.

To correct the LLM's prediction for a target customer, the firm uses the experimental data to estimate the mean prediction error under each assignment. Let $h_k(d,x)=\E[R_{k,i}\mid D_{k,i}=d,X_{k,i}=x,k]$ denote the mean prediction error under assignment $d$ for customers with characteristics $x$ in group $k$. WGC estimates $h_k(d,x)$ using only participants in group $k$, whose group characteristics $Z_k$ are fixed. For a target customer with characteristics $x$, WGC therefore adds $\widehat h_k(1,x)-\widehat h_k(0,x)$ to the LLM's predicted treatment effect.

CGC approximates these group-specific mean errors with a shared calibration function $h(d,x,z)$, which it estimates using prediction errors from all $K$ groups. The additional argument $z$ allows the correction to depend on group characteristics. For a target customer in group $k$, the firm evaluates the fitted function at $z=Z_k$ and adds $\widehat h(1,x,Z_k)-\widehat h(0,x,Z_k)$ to the LLM's predicted treatment effect.

Algorithms~\ref{alg:wgc-rollout} and~\ref{alg:cgc-rollout} use these corrections to make targeting decisions for each customer group. For either method $H\in\{\mathrm{WGC},\mathrm{CGC}\}$, let $\widehat Y_{k,j}^H(d)$ denote the corrected prediction for target customer $j$ in group $k$ under assignment $d$. Both methods use the same LLM prediction $\widetilde Y_{k,j}(d)$. WGC adds the fitted correction $\widehat h_k(d,X^{\rm new}_{k,j})$, and CGC adds $\widehat h(d,X^{\rm new}_{k,j},Z_k)$. The firm then estimates the average treatment effect in group $k$ by averaging the difference between the corrected treatment and control predictions over the same $J$ target customers,
\[
    \widehat\tau_k^H
    = \frac{1}{J}\sum_{j=1}^J
      \bigl[\widehat Y_{k,j}^H(1)-\widehat Y_{k,j}^H(0)\bigr].
\]

To decide whether to target group $k$, the firm considers both $\widehat\tau_k^H$ and its estimated standard error $\widehat{\mathrm{se}}_k^H$. The standard error accounts for the target customers over whom the firm averages and the experimental participants whose outcomes it uses to estimate the correction. The firm chooses the same nominal significance level $\alpha\in(0,1)$ for both methods. It targets group $k$ if the lower endpoint of the two-sided normal interval with nominal level $1-\alpha$ exceeds the minimum worthwhile effect $\tau_{\min}$. Thus,
\begin{equation}
    A_k^H
    = \mathbf{1}\!\left\{
        \widehat\tau_k^H
        - z_{1-\alpha/2}\widehat{\mathrm{se}}_k^H
        > \tau_{\min}
      \right\},
    \label{eq:calibrated-targeting-rule}
\end{equation}
where $z_{1-\alpha/2}$ is the $(1-\alpha/2)$ quantile of the standard normal distribution. For example, at $\alpha=0.05$, the estimated effect must exceed $\tau_{\min}$ by more than $1.96$ standard errors. A smaller $\alpha$ increases this required margin. The margin reflects sampling variability in the target predictions and in the fitted correction. It does not reflect bias in the correction. By pooling observations across groups, CGC can estimate a shared correction precisely. If groups with the same $Z_k$ need different corrections, the corrected estimate for a group can still be too high or too low on average. Section~\ref{sec:cgc-performance} bounds the resulting loss in targeting reward.

\begin{algorithm}[!ht]
\caption{Targeting decisions with Within-Group Calibration (WGC)}
\label{alg:wgc-rollout}
\small
\begin{algorithmic}[1]
\Require Labeled samples $\mathcal D_k$ and target customer characteristics
         $\{X^{\rm new}_{k,j}\}_{j=1}^J$ for $k=1,\ldots,K$, an LLM,
         a specification for the calibration functions $h_k(d,x)$,
         significance level $\alpha$, and minimum worthwhile effect $\tau_{\min}$.
\State Initialize $A_k^{\rm WGC}\gets 0$ for all $k=1,\ldots,K$.
\For{$k=1,\ldots,K$}
  \State For each participant $i$, obtain the LLM prediction
    $\widetilde Y_{k,i}$ under the assigned condition and compute the
    prediction error $R_{k,i}=Y_{k,i}-\widetilde Y_{k,i}$.
  \State Fit $\widehat h_k(d,x)$ to the $N_k$ prediction errors in group $k$
    using $(D_{k,i},X_{k,i})$.
  \State For each target customer $j$, obtain the LLM predictions
    $\widetilde Y_{k,j}(1)$ and $\widetilde Y_{k,j}(0)$ and set
    $\widehat Y_{k,j}^{\rm WGC}(d)\gets\widetilde Y_{k,j}(d)
     +\widehat h_k(d,X^{\rm new}_{k,j})$ for $d=0,1$.
  \State Set $\widehat\tau_k^{\rm WGC}\gets J^{-1}\sum_{j=1}^J
    [\widehat Y_{k,j}^{\rm WGC}(1)-\widehat Y_{k,j}^{\rm WGC}(0)]$.
  \State Compute $\widehat\se_k^{\rm WGC}$ from \eqref{eq:WGC-se} under
    linear calibration or from \eqref{eq:nonlinear-se} under nonlinear
    calibration.
  \If{$\widehat\tau_k^{\rm WGC}-z_{1-\alpha/2}\widehat\se_k^{\rm WGC}>\tau_{\min}$}
    \State Set $A_k^{\rm WGC}\gets 1$.
  \EndIf
\EndFor
\Ensure Targeting decisions $\widehat{\mathcal A}_{\rm WGC}=(A_k^{\rm WGC})_{k=1}^K$.
\end{algorithmic}
\end{algorithm}

For either method $H\in\{\mathrm{WGC},\mathrm{CGC}\}$, let
$\widehat{\mathcal A}_H=(A_k^H)_{k=1}^K$ denote the targeting
decisions it makes from the observed data. Evaluating these decisions
at the true group effects gives the realized targeting reward
$\Pi_K(\widehat{\mathcal A}_H)=\sum_{k=1}^K w_k\Delta_k A_k^H$,
where $\Delta_k=\tau_k-\tau_{\min}$. The change in realized reward
from using CGC in place of WGC is
\begin{equation}
    \Pi_K(\widehat{\mathcal A}_{\rm CGC})
    - \Pi_K(\widehat{\mathcal A}_{\rm WGC})
    = \sum_{k=1}^K w_k\Delta_k
      \bigl(A_k^{\rm CGC}-A_k^{\rm WGC}\bigr).
    \label{eq:targeting-reward-difference}
\end{equation}
Only groups for which the two methods make different targeting
decisions can contribute to this reward difference.

Pooling can change a targeting decision by shifting the corrected
treatment effect estimate, changing its estimated standard error, or
both. To distinguish bias from sampling variability, hold the
populations of all $K$ groups fixed and consider repeated draws of
the experimental and target samples. The bias of method $H$ for group
$k$ is $\E[\widehat\tau_k^H]-\tau_k$. Its standard error,
$\sqrt{\Var(\widehat\tau_k^H)}$, measures how much the estimate varies
across these draws.

Let $\mathcal C$ denote the sample that method $H$ uses to estimate the correction. Each record pairs an experimental participant's observed outcome with the LLM's prediction for that participant under the assigned condition. WGC uses records from group $k$ alone, and CGC uses records from all $K$ groups.

\begin{algorithm}[!ht]
\caption{Targeting decisions with Cross-Group Calibration (CGC)}
\label{alg:cgc-rollout}
\small
\begin{algorithmic}[1]
\Require Labeled samples $\mathcal D_k$, group characteristics $Z_k$, and
         target customer characteristics $\{X^{\rm new}_{k,j}\}_{j=1}^J$
         for $k=1,\ldots,K$, an LLM, a specification for the shared
         calibration function $h(d,x,z)$, significance level $\alpha$,
         and minimum worthwhile effect $\tau_{\min}$.
\State Initialize $A_k^{\rm CGC}\gets 0$ for all $k=1,\ldots,K$.
\State For each participant $i$ in each group $k$, obtain the LLM
  prediction $\widetilde Y_{k,i}$ under the assigned condition and compute
  the prediction error $R_{k,i}=Y_{k,i}-\widetilde Y_{k,i}$.
\State Fit one function $\widehat h(d,x,z)$ to the prediction errors
  pooled across all $K$ groups using $(D_{k,i},X_{k,i},Z_k)$.
\For{$k=1,\ldots,K$}
  \State For each target customer $j$, obtain the LLM predictions
    $\widetilde Y_{k,j}(1)$ and $\widetilde Y_{k,j}(0)$ and set
    $\widehat Y_{k,j}^{\rm CGC}(d)\gets\widetilde Y_{k,j}(d)
     +\widehat h(d,X^{\rm new}_{k,j},Z_k)$ for $d=0,1$.
  \State Set $\widehat\tau_k^{\rm CGC}\gets J^{-1}\sum_{j=1}^J
    [\widehat Y_{k,j}^{\rm CGC}(1)-\widehat Y_{k,j}^{\rm CGC}(0)]$.
  \State Compute $\widehat\se_k^{\rm CGC}$ from \eqref{eq:global-se} under
    linear calibration or from \eqref{eq:nonlinear-se} under nonlinear
    calibration.
  \If{$\widehat\tau_k^{\rm CGC}-z_{1-\alpha/2}\widehat\se_k^{\rm CGC}>\tau_{\min}$}
    \State Set $A_k^{\rm CGC}\gets 1$.
  \EndIf
\EndFor
\Ensure Targeting decisions $\widehat{\mathcal A}_{\rm CGC}=(A_k^{\rm CGC})_{k=1}^K$.
\end{algorithmic}
\end{algorithm}

Fix the calibration sample $\mathcal C$ and the resulting fitted
correction. Consider drawing $J$ target customers at random from group
$k$ and obtaining two LLM predictions for each customer, one under
treatment and one under control. Across repeated draws, the corrected
treatment effect estimate $\widehat\tau_k^H$ depends on which customers
are sampled and on the LLM's responses, which may differ even for the
same customer profile and assignment. Its conditional variance over
these draws is $\Var(\widehat\tau_k^H\mid\mathcal C)$, and its
conditional mean is $\E[\widehat\tau_k^H\mid\mathcal C]$. When we
also allow the calibration sample to vary, the law of total variance gives
\begin{equation}
    \Var(\widehat\tau_k^H)
    =
    \underbrace{\E\!\left[\Var(\widehat\tau_k^H\mid\mathcal C)\right]}
               _{\text{variation from target sampling and LLM predictions}}
    +
    \underbrace{\Var\!\left(\E[\widehat\tau_k^H\mid\mathcal C]\right)}
               _{\text{variation from estimating the correction (\emph{calibration variance})}}.
    \label{eq:total-variance}
\end{equation}

The first component averages the conditional variance of the corrected
treatment effect estimate for group $k$ over possible calibration
samples. For any given fitted correction, averaging over more target
customers smooths out both differences in the customer profiles drawn
and randomness in the LLM's responses. If the corrected treatment--control
differences are independent draws from the same distribution with finite
variance, then $\Var(\widehat\tau_k^H\mid\mathcal C)\to 0$ as
$J\to\infty$.

The second component measures how much the mean corrected estimate for
group $k$ would change if a different set of customers had participated
in the experiment. Their outcomes could yield a different fitted
correction, which the firm would then apply to every target customer
in the group. Even with enough target customers to determine the mean
estimate for a given correction arbitrarily precisely, that mean can
still depend on which experimental participants supplied the data for
the correction. 

The firm takes the square root of the sum of the two estimated
components to obtain the standard error in Equation
\eqref{eq:calibrated-targeting-rule}. Thus, even when the estimated
effect exceeds $\tau_{\min}$, uncertainty about the correction can
keep the lower decision bound below $\tau_{\min}$. We next show how
to compute the corrected effect and its standard error for both
methods, first with linear calibration in
Section~\ref{subsec:linear-calibration} and then with nonlinear
calibration in Section~\ref{subsec:nonlinear-calibration}.

\subsection{Linear Calibration}
\label{subsec:linear-calibration}

To calibrate the LLM predictions, the firm fits a linear model to the prediction errors $R_{k,i}$ observed in the randomized experiment. Within each group, the model allows the mean error to differ between treatment and control and assumes that each customer characteristic has the same coefficient under both assignments.

WGC specifies a separate calibration function $h_k(d,x)$ for each group $k$. CGC uses a shared calibration function $h(d,x,z)$, which we denote by $h_{\btheta}(d,x,z)$ to make its coefficient vector $\btheta$ explicit. The two specifications are
\begin{align}
    \text{WGC:} & \qquad h_k(d,x)
    = b_{0,k}+x^\top b_{Xk}+ b_{Dk} d, \label{eq:h_WGC}\\
    \text{CGC:} & \qquad h_{\btheta}(d,x,z)
    = \theta_0+z^\top\theta_Z+x^\top\theta_X
       + \bigl(\theta_D+z^\top\theta_{DZ}\bigr)d.
    \label{eq:h_CGC}
\end{align}
In both models, the coefficient on $D_{k,i}$ gives the difference between the mean prediction errors under treatment and control for customers with the same characteristics in group $k$. WGC gives each group its own coefficient $b_{Dk}$. CGC models this coefficient as $\theta_D+Z_k^\top\theta_{DZ}$, allowing it to vary with the group's observed characteristics.

The firm estimates the coefficients by least squares. For WGC, it uses the prediction errors from the $N_k$ experimental participants in group $k$ and solves
\[
    (\widehat b_{0,k},\widehat b_{Xk},\widehat b_{Dk})
    = \arg\min_{a,\,\beta,\,b}
      \sum_{i=1}^{N_k}
      \bigl(R_{k,i}-a-X_{k,i}^\top\beta-bD_{k,i}\bigr)^2.
\]
For CGC, the firm pools the prediction errors from all $K$ groups in the experiment and estimates
\begin{equation}
    \widehat{\btheta}
    = \arg\min_{\btheta}
      \sum_{k=1}^K\sum_{i=1}^{N_k}
      \bigl\{R_{k,i}
      -h_{\btheta}(D_{k,i},X_{k,i},Z_k)\bigr\}^2.
    \label{eq:pool}
\end{equation}

To correct the LLM's predicted treatment effect $U_{k,j}$ for target customer $j$ in group $k$, the firm adds the fitted mean error under treatment and subtracts the fitted mean error under control. For the same customer, the terms involving only customer and group characteristics cancel, leaving the fitted coefficient on $D_{k,i}$. Because this correction is the same for every target customer in group $k$, the firm can add it directly to the group's average LLM-predicted treatment effect, $\widehat\tau_k^{\rm LLM}$. The corrected estimates are
\begin{align}
    \widehat\tau_k^{\rm WGC}
    &= \widehat\tau_k^{\rm LLM}+\widehat b_{Dk}, \notag\\
    \widehat\tau_k^{\rm CGC}
    &= \widehat\tau_k^{\rm LLM}
       +\widehat\theta_D+Z_k^\top\widehat\theta_{DZ}.
    \label{eq:global-ate}
\end{align}
Two groups with the same $Z_k$ receive the same CGC correction. Their corrected treatment effect estimates can still differ because the firm computes $\widehat\tau_k^{\rm LLM}$ separately for each group.

Suppose the target and calibration samples are independent. For a fixed calibration sample $\mathcal C$, each linear model adds a constant to $\widehat\tau_k^{\rm LLM}$. As the firm draws new target customers and generates their paired LLM predictions, the corrected estimate therefore has the same variance as the original LLM estimate. That is, $\Var(\widehat\tau_k^H\mid\mathcal C) =\Var(\widehat\tau_k^{\rm LLM})$ for every $\mathcal C$. Averaging this conditional variance over calibration samples gives the first component of Equation \eqref{eq:total-variance}, which both methods estimate by $\widehat V_k^{\rm LLM}$.

For the second component, averaging over target samples gives $\E[\widehat\tau_k^{\rm LLM}]$ plus the correction fitted on $\mathcal C$. Only the fitted correction varies across calibration samples. For WGC, the correction is the treatment coefficient from group $k$'s regression. For CGC, it is the treatment coefficient from the pooled regression evaluated at $Z_k$. Adding the estimated variance of each method's correction to $\widehat V_k^{\rm LLM}$ and taking the square root gives
\begin{align}
    \widehat{\se}_k^{\rm WGC}
    &= \sqrt{\widehat V_k^{\rm LLM}
       + \widehat{\Var}(\widehat b_{Dk})}, \label{eq:WGC-se} \\
    \widehat{\se}_k^{\rm CGC}
    &= \sqrt{\widehat V_k^{\rm LLM}
       + \widehat{\Var}\!\left(
           \widehat\theta_D+Z_k^\top\widehat\theta_{DZ}
         \right)}.
    \label{eq:global-se}
\end{align}

Under linear calibration, the second term under each square root in \eqref{eq:WGC-se} and \eqref{eq:global-se} estimates the calibration variance defined in Equation~\eqref{eq:total-variance}. For WGC, this term is the squared standard error reported for the treatment coefficient $\widehat b_{Dk}$ in group $k$'s regression. For CGC, we denote the corresponding estimate by $\widehat V_K^{\rm cal}(Z_k)$. Using the joint covariance matrix of the treatment and interaction coefficient estimates from the pooled regression, the firm obtains
\[
\begin{aligned}
    \widehat V_K^{\rm cal}(Z_k)
    &= \widehat{\Var}\!\left(
        \widehat\theta_D+Z_k^\top\widehat\theta_{DZ}
       \right)   = \begin{bmatrix} 1 & Z_k^\top \end{bmatrix}
       \widehat{\operatorname{Cov}}\!\left(
       \begin{bmatrix}
           \widehat\theta_D\\
           \widehat\theta_{DZ}
       \end{bmatrix}
       \right)
       \begin{bmatrix} 1\\ Z_k \end{bmatrix}.
\end{aligned}
\]
We estimate this covariance matrix with a sandwich estimator whose regression scores are centered within each group and assignment. The estimate therefore measures sampling variation in the fitted correction with the group populations held fixed. In the balanced design of Section~\ref{sec:cgc-performance}, which omits customer covariates, it reduces to Equation~\eqref{eq:small-portfolio-se} in Appendix~\ref{app:cgc-proofs}.

\subsection{Nonlinear Calibration}
\label{subsec:nonlinear-calibration}

The linear specification in Section~\ref{subsec:linear-calibration} restricts the correction in two ways. Every customer in a group receives the same correction to the LLM's predicted treatment effect. Under CGC, the correction is also linear in the group characteristics $Z_k$. However, the LLM may overstate the treatment effect for some customers in a group and understate it for others. Its bias may also depend on combinations of group characteristics that a linear function of $Z_k$ misses. We therefore allow more flexible calibration functions. The mean prediction errors under treatment and control can depend differently on customer characteristics $X_{k,i}$, and under CGC they can depend nonlinearly on $Z_k$.

Both methods fit the prediction errors $R_{k,i}$ observed in the
firm's randomized experiment. WGC uses the $N_k$ participants in
group $k$ to fit a nonlinear function $\widehat h_k(d,x)$. CGC uses
participants from all $K$ groups to fit a shared function
$\widehat h(d,x,z)$. The squared-error criteria from
Section~\ref{subsec:linear-calibration} apply to either fit. For
example, the firm can use a neural network with one hidden layer to
predict each participant's error from the assigned condition and
customer characteristics, including group characteristics as
additional inputs under CGC.

For each target customer $j$ in group $k$, the firm evaluates the
fitted function under treatment and control at the same customer
characteristics $X_{k,j}^{\rm new}$. It adds the difference between
these two fitted errors to the LLM's predicted treatment effect
$U_{k,j}$. Denote the resulting corrected differences by
\[
\begin{aligned}
    T_{k,j}^{\rm WGC}
    &= U_{k,j}
       + \widehat h_k(1,X_{k,j}^{\rm new})
       - \widehat h_k(0,X_{k,j}^{\rm new}),\\
    T_{k,j}^{\rm CGC}
    &= U_{k,j}
       + \widehat h(1,X_{k,j}^{\rm new},Z_k)
       - \widehat h(0,X_{k,j}^{\rm new},Z_k).
\end{aligned}
\]
For either method $H\in\{\mathrm{WGC},\mathrm{CGC}\}$, the corrected
group estimate is
$\widehat\tau_k^H=J^{-1}\sum_{j=1}^J T_{k,j}^H$.
Thus, CGC uses experimental prediction errors from all groups to
fit the correction and averages the corrected predictions over
group $k$'s own target customers.

To compute the standard error, suppose the target and calibration
samples are independent. For the first component of
\eqref{eq:total-variance}, hold the fitted function fixed. A new
target customer brings both a new pair of LLM predictions and,
potentially, a different correction. With independent draws of target
customers and their prediction pairs, the firm therefore estimates
this component by dividing the sample variance of the $J$ corrected
differences $T_{k,j}^H$ by $J$, denoted by $s_k^2(\{T_{k,j}^H\}_{j=1}^J)/J$. If the fitted correction is constant
within the group, this expression reduces to
$\widehat V_k^{\rm LLM}$, as in the linear specification.

To estimate the calibration variance, the firm holds the target
customers and their paired LLM predictions fixed and varies the
experimental sample. It draws bootstrap samples of participant
records within each group, preserving any treatment and control
counts fixed by the experimental design. In each bootstrap sample,
WGC refits the function for group $k$ using that group's records.
CGC refits one shared function using the resampled records from all
$K$ groups and applies that fit to every group.

Let $\widehat\tau_k^{H,*}$ denote the group estimate recomputed in a
bootstrap sample, and let $\widehat{\Var}_*(\widehat\tau_k^{H,*})$
denote its sample variance across bootstrap samples. Because every
refit is evaluated on the same target customers and predictions, this
variance measures how much the average fitted correction changes
across refits. Using the observed target profiles to represent group
$k$'s target population gives the standard error estimate
\begin{equation}
    \widehat{\se}_k^H
    =
    \sqrt{
        \frac{s_k^2(\{T_{k,j}^H\}_{j=1}^J)}{J}
        + \widehat{\Var}_*(\widehat\tau_k^{H,*})
    }.
    \label{eq:nonlinear-se}
\end{equation}
For CGC, we retain the notation $\widehat V_K^{\rm cal}(Z_k)$ for the
estimated calibration variance. When the correction depends on customer characteristics,
this variance also depends on which customers enter the average.
Two groups with the same $Z_k$ can therefore have different
calibration variances. For either method $H$, the firm targets group
$k$ if the lower bound computed from $\widehat\tau_k^H$ and
$\widehat{\se}_k^H$ in \eqref{eq:calibrated-targeting-rule} exceeds
$\tau_{\min}$.

\section{Theoretical Guarantees for Cross-Group Calibration}
\label{sec:cgc-performance}

In this section, we compare the total targeting rewards of CGC and WGC under the linear calibration models of Section~\ref{subsec:linear-calibration}, omitting individual covariates $X$. Section~\ref{sec:large-portfolio} holds the sample size per group fixed as the number of groups grows. If the LLM's treatment-effect bias varies sufficiently little among groups with the same observed characteristics and each group has enough paired LLM predictions, CGC outperforms WGC with probability approaching one. For a fixed number of groups, Section~\ref{sec:finite-pooling} gives a lower bound on CGC's expected reward gain.

\subsection{Performance Guarantees for a Large Number of Groups}
\label{sec:large-portfolio}

In this subsection, we compare the total targeting rewards of CGC and WGC as the number of groups $K$ grows, holding the experimental sample size $N$ per group fixed. For example, a firm testing a promotion may make separate targeting decisions for new and returning customers in each city. Each additional city contributes two groups, even if few customers participate in each. CGC can pool prediction errors across all $K$ groups, while WGC estimates each group's correction from its own $N$ observations.

We model each group as a draw from a common distribution over possible group populations. Let $\mathcal F_k$ describe the population drawn for group $k$, including its observed characteristics $Z_k$, true treatment effect $\tau_k$, and distribution of LLM predictions. We then sample experimental participants and target customers from that population. Write $\mathcal F_{1:K}=(\mathcal F_1,\ldots,\mathcal F_K)$ for the population information across all $K$ groups. The LLM's treatment-effect bias in group $k$ is $\delta_k=\E[\widehat\tau_k^{\rm LLM}\mid\mathcal F_k]-\tau_k$, so the group-specific correction is $-\delta_k$.  To estimate the mean correction given $Z_k$, CGC includes $\psi_k=\psi(Z_k)$ and its interaction with treatment assignment, $D_{k,i}\psi_k$, in the pooled regression \eqref{eq:pool}. Here $\psi_k$ contains an intercept and a fixed set of functions of $Z_k$. Groups with the same $Z_k$ therefore receive the same fitted correction even if their true effects or LLM biases differ. The next assumption specifies how sampling proceeds across and within groups and how the firm randomly assigns experimental participants to treatment or control.

\begin{assumption}[Experiment sampling]\label{as:cgc-design}
For each group $k$, we draw $\mathcal F_k$ from a common distribution over group populations. From that population, we randomly sample $N$ experimental participants and, in the finite-query setting, $J$ target customers. With $N\geq 4$ fixed and even, we choose $N/2$ experimental participants uniformly at random for treatment and assign the rest to control. We repeat these steps independently across groups. The true effect $\tau_k$, the mean LLM-predicted effect $\tau_k+\delta_k$, and each component of $\psi_k$ have finite second moments. The matrix $\E[\psi_k\psi_k^\top]$ is nonsingular.
\end{assumption}

For each $K$, the reward weights $w_k$ are deterministic, nonnegative, and sum to one. We assume that the largest weight $\max_{k\leq K}w_k$ tends to zero as $K$ grows. Equal weights $w_k=1/K$ satisfy this condition. The next assumption specifies the distribution of calibration residuals under treatment and control within each group. This allows us to quantify how precisely WGC estimates the group's correction.

\begin{assumption}[Calibration residuals]\label{as:cgc-residual}
For a group with $Z_k=z$, let
$\alpha_k=\E[R_{k,i}\mid\mathcal F_k,D_{k,i}=0]$ denote its mean residual
under control. The prediction error satisfies
\[
 R_{k,i}=Y_{k,i}-\widetilde Y_{k,i}
        =\alpha_k-\delta_kD_{k,i}+e_{k,i}.
\]
Conditional on $\mathcal F_k$ and the treatment assignments in group $k$, the errors $e_{k,1},\ldots,e_{k,N}$ are independent normal variables with mean zero. Their common conditional variance is $\sigma_{R,z}^2$ when $Z_k=z$, with $\sigma_{R,z}>0$ and $\E[\sigma_{R,Z_k}^2]<\infty$.
\end{assumption}

Under Assumption~\ref{as:cgc-residual}, the mean residual in group $k$ is $\alpha_k-\delta_k$ under treatment and $\alpha_k$ under control. Their difference is the correction $-\delta_k$, so WGC estimates it without bias using the difference in sample means, $\widehat b_{Dk}=\bar R_{k,1}-\bar R_{k,0}$. Conditional on $\mathcal F_k$ and the treatment assignments, the two sample means are independent. For $Z_k=z$, each has variance $2\sigma_{R,z}^2/N$ because it averages $N/2$ residuals. Their difference therefore has standard error $r_z=2\sigma_{R,z}/\sqrt N$. WGC estimates $r_z^2$ by $\widehat r_k^2=2(s_{k,1}^2+s_{k,0}^2)/N$, where $s_{k,d}^2$ is the sample residual variance under assignment $d$.

When $N$ is small, uncertainty in the estimated correction can cause WGC to miss a profitable group. Even when $\tau_k>\tau_{\min}$, the lower confidence bound for the group's treatment effect can fall below $\tau_{\min}$, leaving the group untargeted. CGC pools residuals across groups to learn how the mean correction depends on $Z_k$. The next assumption specifies this relationship and describes how much the LLM bias varies among groups with the same observed characteristics.

\begin{assumption}[Variation in LLM bias across groups]\label{as:cgc-bias}
\textup{(a)} Conditional on $Z_k$, the bias $\delta_k$ is independent
of the true effect $\tau_k$.
\textup{(b)} The bias in group $k$ satisfies
\begin{equation}
 \delta_k=\psi_k^\top a+\xi_k,\qquad
 \xi_k\mid Z_k=z\sim N(0,\sigma_{\delta,z}^2),
\end{equation}
where the coefficient vector $a$ is common to all groups.
\end{assumption}

Under Assumption~\ref{as:cgc-bias}, groups with the same observed characteristics $Z_k$ share a mean LLM treatment-effect bias $\psi_k^\top a$. CGC pools residuals across groups to estimate the corresponding mean correction $-\psi_k^\top a$. Even if CGC learns this correction exactly, it leaves a group-specific bias $\xi_k=\delta_k-\psi_k^\top a$. Among groups with $Z_k=z$, this remaining bias has standard deviation $\sigma_{\delta,z}$ and is independent of the true treatment effect $\tau_k$.

In the promotion example, let $Z_k$ record city tier and customer type. Including their indicators and interactions in $\psi_k$ allows the difference in mean LLM bias between new and returning customers to vary by tier. The returning-customer groups in 30 tier~2 cities share the descriptor $z=(\text{tier 2},\text{returning})$. If the LLM overstates the promotion's effect on their response rate by three percentage points on average, the shared correction subtracts three points from each group's predicted effect. In a city where the LLM predicts a six-point increase and the true increase is two points, the corrected prediction is three points, leaving a one-point bias $\xi_k$. For this $z$, $\sigma_{\delta,z}$ is the standard deviation of these remaining biases across the 30 cities.

Let $\bar\sigma_\delta=\operatorname*{ess\,sup}_z\sigma_{\delta,z}$
denote the smallest number such that
$\sigma_{\delta,Z_k}\leq\bar\sigma_\delta$ with probability one.
In the promotion example, each combination of city tier and customer
type has its own standard deviation of remaining bias across cities.
Among combinations with positive probability, $\bar\sigma_\delta$ is
the largest of these standard deviations.

WGC and CGC add their respective corrections to the same estimate of
group $k$'s mean LLM contrast,
$\widehat\tau_k^{\rm LLM}=J^{-1}\sum_{j=1}^J U_{k,j}$.
The next assumption bounds the variance of the LLM contrasts across
target customers within each group, allowing us to quantify the
sampling uncertainty in this estimate.

\begin{assumption}[Sampling of target pairs]\label{as:cgc-finite}
Conditional on $\mathcal F_k$, the LLM contrasts $U_{k,1},\ldots,U_{k,J}$
for the $J\geq2$ target customers in group $k$ are independent draws
from a common distribution with mean $\tau_k+\delta_k$ and variance at
most $s^2$, where $s\geq0$ is finite and common to all groups and query
counts. Conditional on $\mathcal F_{1:K}$, the target samples are
independent of the experimental samples used for calibration.
\end{assumption}

The conditional standard error of the mean LLM contrast is therefore
at most $s/\sqrt J$. The following theorem
compares the total targeting rewards of CGC and WGC as the number of
groups $K$ grows while $N$ and $J$ remain fixed.

\begin{theorem}[Targeting rewards as the number of groups grows]
\label{thm:cgc-finite}
Suppose Assumptions~\ref{as:cgc-design}--\ref{as:cgc-bias} hold. For a fixed experimental sample size $N$ per group, define
\[
 B_N
 :=\E\!\left[\Delta_k^+
     \Phi\!\left(-\frac{\sqrt{N}\,\Delta_k}{2\sigma_{R,Z_k}}\right)\right],
\]
where $\Phi$ is the standard normal distribution function. For a fixed number $J\geq2$ of query pairs per group, suppose Assumption~\ref{as:cgc-finite} also holds. If
\[
 B_N-\bar\sigma_\delta>(1+z_{1-\alpha/2})\frac{s}{\sqrt J},
\]
then
\[
 \lim_{K\to\infty}P\!\left(\Pi_K(\widehat{\mathcal A}_{\rm CGC})>\Pi_K(\widehat{\mathcal A}_{\rm WGC})\right)=1.
\]
With infinitely many query pairs per group, the same conclusion holds whenever $B_N>\bar\sigma_\delta$.
\end{theorem}

To interpret the gap $B_N-\bar\sigma_\delta$, first suppose each group's mean LLM contrast is known. WGC still estimates its correction from $N$ experimental participants. For a profitable group with net gain $\Delta_k=\tau_k-\tau_{\min}>0$, WGC's estimated net gain is nonpositive with probability $\Phi(-\Delta_k/r_{Z_k})$, where $r_z=2\sigma_{R,z}/\sqrt N$. For a profitable group, $\Delta_k$ is the gain forgone when WGC's estimated net gain is nonpositive. The probability of this event depends on both the true gain $\Delta_k$ and the standard error $r_{Z_k}$ of the group's correction. Averaging the gain forgone on these misses across all groups gives $B_N$. It is a lower bound on WGC's expected reward loss relative to targeting exactly the profitable groups.

In the same setting, CGC learns the mean correction as $K$ grows, and its calibration margin vanishes. Its limiting estimate of group $k$'s net gain is $\Delta_k+\xi_k$. CGC misses a profitable group only if the remaining bias $\xi_k$ pulls its estimated net gain down to zero or below. It targets an unprofitable group only if the bias pushes the estimate above zero. In either case, the loss in that group is $|\Delta_k|$, the distance from the true net gain to zero. The bias must move the estimate by at least that much, so $|\Delta_k|\leq|\xi_k|$. Since $\E[|\xi_k|\mid Z_k=z]\leq\sigma_{\delta,z}$, $\bar\sigma_\delta$ bounds CGC's limiting expected loss. Thus, $B_N-\bar\sigma_\delta$ gives a lower bound on CGC's reward advantage when the group means are known.

With infinitely many LLM query pairs, each group's mean LLM contrast is known. The gap $B_N-\bar\sigma_\delta$ then gives an asymptotic lower bound on CGC's reward gain over WGC. If the gap is positive, the probability that CGC earns a higher total targeting reward approaches one as $K$ grows.

With $J$ query pairs per group, the theorem allows $s/\sqrt{J}$ for uncertainty in estimating the mean LLM contrast. Because the firm targets a group only when the lower confidence bound on its treatment effect exceeds $\tau_{\min}$, the theorem also allows $z_{1-\alpha/2}s/\sqrt{J}$ for the confidence margin. When $B_N>\bar\sigma_\delta$, the same reward guarantee holds if
\[
 J>\left(\frac{(1+z_{1-\alpha/2})s}
               {B_N-\bar\sigma_\delta}\right)^2.
\]
A larger gap lowers this threshold, while greater variation in customers' LLM contrasts raises it. For example, if $\alpha=0.05$ and $s$ is twice the gap, the threshold is approximately $35.05$, so $36$ query pairs per group suffice. Since the threshold is independent of $K$, the firm can keep $J$ fixed as it adds groups.

\subsection{Performance Guarantees for a Small Number of Groups}
\label{sec:finite-pooling}

Section~\ref{sec:large-portfolio} shows when CGC earns a higher total targeting reward than WGC as the number of groups grows. A regional brand that makes separate promotion decisions for new and returning customers in each of three provinces has only six groups from which to estimate a shared correction. With so few groups, uncertainty in that correction can affect which groups the firm targets. We therefore fix $K$, $N$, $J$, and $\alpha$ and compare expected total targeting rewards conditional on the observed group characteristics $\boldsymbol Z=(Z_1,\ldots,Z_K)$. The expectation averages over group populations with these characteristics and over the experimental and target samples drawn from them.

For the coding $\psi_k=(1,Z_k^\top)^\top$ in Equation \eqref{eq:global-ate},
let $\widehat b=(\widehat\theta_D,\widehat\theta_{DZ}^\top)^\top$.
Then CGC's fitted correction for group $k$ is
$\psi_k^\top\widehat b=\widehat\theta_D+Z_k^\top\widehat\theta_{DZ}$.

\begin{theorem}[A lower bound on the reward gain from CGC]
\label{thm:finite-pool}
Fix $K$, $N$, $J$, and $0<\alpha<1$. Suppose
Assumptions~\ref{as:cgc-design}, \ref{as:cgc-residual},
\ref{as:cgc-bias}, and~\ref{as:cgc-finite} hold. Given
$\boldsymbol Z$, let the reward weights $w_k\geq 0$ be fixed
and sum to one. Define
\[
 B_N(\boldsymbol Z)
 :=\E\!\left[
   \sum_{k=1}^K w_k\Delta_k^+
   \Phi\!\left(-\frac{\sqrt N\,\Delta_k}{2\sigma_{R,Z_k}}\right)
   \,\middle|\,\boldsymbol Z
 \right].
\]
Let $q_k=\Var(\psi_k^\top\widehat b\mid\mathcal F_{1:K})$ denote
the sampling variance of CGC's fitted correction for group $k$.
Then
\begin{equation}
\begin{aligned}
 &\E\!\left[
   \Pi_K(\widehat{\mathcal A}_{\rm CGC})
   -\Pi_K(\widehat{\mathcal A}_{\rm WGC})
   \,\middle|\,\boldsymbol Z
 \right]\\
 &\quad\geq
 \underbrace{B_N(\boldsymbol Z)-\frac{s}{2\sqrt J}}
   _{\textup{lower bound on WGC's missed gain}}
 -
 \underbrace{\sum_{k=1}^K w_k
   \sqrt{\frac{\Var(\delta_k+\psi_k^\top\widehat b
                     \mid\boldsymbol Z)}{2\pi}}}
   _{\textup{CGC's calibration error}}\\[0.8ex]
 &\qquad-
 \underbrace{z_{1-\alpha/2}\sum_{k=1}^K w_k\sqrt{s^2/J+q_k}}
   _{\textup{CGC's confidence margin}}
 -
 \underbrace{\frac{s}{2\sqrt J}}
   _{\textup{CGC's error in the mean LLM contrast}} .
\end{aligned}
\label{eq:finite-portfolio-gain}
\end{equation}
If the right-hand side is positive, CGC earns a higher conditional
expected total targeting reward than WGC.
\end{theorem}

The first term adapts $B_N$ from Theorem~\ref{thm:cgc-finite} to the
firm's fixed $K$ groups. When each group's mean LLM contrast is known,
$B_N(\boldsymbol Z)$ counts WGC's expected missed gains using the
groups' observed characteristics and reward weights. With $J$ query
pairs, a sample mean above the group mean can lead WGC to target a
profitable group counted as missed. We deduct $s/(2\sqrt J)$ to allow
for this recovered gain. 

The last three terms bound CGC's expected loss. If CGC skips a
profitable group, the gain forgone is at most the confidence margin
plus the amounts by which the fitted correction and the sample mean
LLM contrast lower the estimate. If CGC targets an unprofitable
group, its loss is at most the amounts by which these errors raise
the estimate.

\emph{CGC's calibration error.} Group $k$ needs the correction
$-\delta_k$, so applying the pooled correction $\psi_k^\top\widehat b$
leaves an error of $\delta_k+\psi_k^\top\widehat b$. Conditional on
$\boldsymbol Z$, this error is normal with mean zero because it combines
the normal calibration errors in Assumption~\ref{as:cgc-residual} and
the normal deviations in group bias in Assumption~\ref{as:cgc-bias}\textup{(b)}.
It is independent of the true gain $\Delta_k$ by
Assumption~\ref{as:cgc-bias}\textup{(a)}. A mean-zero normal error with
standard deviation $\sigma$ has expected absolute value $\sigma\sqrt{2/\pi}$.
By symmetry, overestimates and underestimates each contribute half this
amount, giving $\sigma/\sqrt{2\pi}$ for the direction that can hurt
the targeting decision.

\emph{CGC's confidence margin.} The fitted
correction has sampling variance $q_k$, and the sample mean LLM contrast has sampling variance at most $s^2/J$. Together these give an upper
bound of $z_{1-\alpha/2}\sqrt{s^2/J+q_k}$ on the expected margin
for group $k$.

\emph{CGC's error in the mean LLM contrast.} The mean LLM contrast
among the $J$ sampled customers varies around the group mean
$\tau_k+\delta_k$, with standard error at most $s/\sqrt J$. A low
sample mean can cause CGC to miss a profitable group, and a high one
can cause it to target an unprofitable group. Since the sample mean
is unbiased, overestimates and underestimates each account for half
the expected absolute deviation from the group mean, giving a bound
of $s/(2\sqrt J)$ in either direction.

\section{Benchmarks and Evaluation Metrics}
\label{sec:benchmarks-metrics}

To further assess the targeting gains from CGC, we complement the theoretical results of Section~\ref{sec:cgc-performance} with an Expedia hotel-ranking study and simulations using synthetic data. This section introduces the benchmarks and evaluation metrics used in these studies. 

\subsection{Benchmarks}
\label{sec:benchmarks}

In Section~\ref{sec:calibrated-rollout}, we described in detail how a firm can use observed human outcomes to calibrate LLM predictions, either within each group using WGC (Algorithm~\ref{alg:wgc-rollout}) or across groups using CGC (Algorithm~\ref{alg:cgc-rollout}). To assess the value of combining these two sources of feedback, we include two additional benchmarks. \emph{Only Human} uses the outcomes observed in the randomized experiment, and \emph{Only LLM} uses the predictions elicited from the LLM.

\emph{Only Human} estimates the treatment effect within group $k$ by
comparing the observed outcomes of users assigned to treatment and control.
We regress $Y_{k,i}$ on an intercept and the treatment indicator $D_{k,i}$,
adjusting for individual covariates $X_{k,i}$ when available. The treatment
coefficient $\widehat\tau_k^{\rm OLS}$ and its standard error enter the
targeting decision. Without covariates, this estimate equals the difference
in mean outcomes between treated and control users in the group.

\emph{Only LLM} queries the model twice for each target user in group $k$.
It holds the user and group characteristics fixed and asks for the outcome
under treatment and under control. Averaging the $J$ paired differences
gives the group effect estimate $\widehat\tau_k^{\rm LLM}$ in
Equation~\eqref{eq:target-contrast}. Its standard error is the sample
standard deviation of the paired differences divided by $\sqrt{J}$.

All four methods use the targeting rule in Equation~\eqref{eq:calibrated-targeting-rule}. Each method $H$ supplies its own effect estimate $\widehat\tau_k^H$ and standard error $\widehat\se_k^H$. Within each study, all methods use the same $\alpha$ and $\tau_{\min}$. Table~\ref{tab:benchmark-summary} gives the effect estimate and standard
error used by each method in the linear calibration comparisons with
independent target and calibration samples.

\begin{table}[!htbp]
\vspace{-0.1in}
\centering
\begin{tabular}{@{}lll@{}}
\toprule
Method & Group treatment-effect estimate & Standard error \\
\midrule
Only Human
& $\widehat\tau_k^{\rm OLS}$
& $\sqrt{\widehat V_k^{\rm OLS}}$ \\
Only LLM
& $\widehat\tau_k^{\rm LLM}$
& $\sqrt{\widehat V_k^{\rm LLM}}$ \\
WGC
& $\widehat\tau_k^{\rm LLM}+\widehat b_{Dk}$
& $\sqrt{\widehat V_k^{\rm LLM}+\widehat\Var(\widehat b_{Dk})}$ \\
CGC
& $\widehat\tau_k^{\rm LLM}+\widehat\theta_D
   +Z_k^\top\widehat\theta_{DZ}$
& $\sqrt{\widehat V_k^{\rm LLM}+\widehat V_K^{\rm cal}(Z_k)}$ \\
\bottomrule
\end{tabular}
\caption{Effect estimates and standard errors for the linear calibration comparisons}
\label{tab:benchmark-summary}
\vspace{-0.3in}
\end{table}

\subsection{Evaluation Metrics}
\label{sec:evaluation-metrics}
In this subsection, we introduce metrics for comparing the reward each
method earns, the accuracy of its targeting decisions, and the error in
its group treatment-effect estimates.

Our primary measure is the \emph{optimality ratio} (OR). The oracle targets every group with $\Delta_k>0$. When its reward is positive, the OR value earned by method $H$ is
\begin{equation}
\mathrm{OR}^H
=\frac{\Pi_K(\widehat{\mathcal A}_H)}{\Pi_K(\mathcal A^*)}
=\frac{\sum_{k=1}^K w_k\Delta_k A_k^H}
      {\sum_{k=1}^K w_k\Delta_k^+}.
\label{eq:or}
\end{equation}

\emph{Decision accuracy} is the fraction of groups for which method $H$
takes the oracle action,
\begin{equation}
\mathrm{Acc}^H
=\frac{1}{K}\sum_{k=1}^K\mathbf 1\{A_k^H=A_k^*\}.
\label{eq:decacc}
\end{equation}
Each correct decision counts equally. 

Finally, we compare effect estimates across all $K$ groups, including
those a method leaves untargeted. \emph{Mean absolute error} (MAE) gives
the average size of the estimation error in the units of the outcome.
\emph{Root mean squared error} (RMSE) gives greater weight to large
errors by squaring each group's error before averaging. For method $H$,
\begin{equation}
\mathrm{MAE}^H
=\frac{1}{K}\sum_{k=1}^K|\widehat\tau_k^H-\tau_k|,
\qquad
\mathrm{RMSE}^H
=\left\{\frac{1}{K}\sum_{k=1}^K
  (\widehat\tau_k^H-\tau_k)^2\right\}^{1/2}.
\label{eq:absbias}
\end{equation}

\section{Can CGC Improve Targeting? Evidence from Expedia’s Hotel-Ranking Experiment}
\label{sec:expedia-scenario18}

We now use publicly released data from Expedia's randomized hotel-ranking experiment to evaluate whether pooling LLM prediction errors improves group-level targeting with few labeled observations per group. CGC applies to both offline and online interventions. We chose this online setting because the data link the ranking shown in each search to the customer's subsequent clicks and bookings.\footnote{\url{www.kaggle.com/c/expedia-personalized-sort/data}} In the original experiment, Expedia randomly assigned each search to one of two conditions: customers saw hotels either in the order chosen by Expedia's personalized ranking algorithm or in random order. The targeting task in our evaluation is to decide which search groups should receive the personalized ranking. To inform these decisions, we prompt two LLMs, \texttt{gpt-6-luna} and \texttt{DeepSeek-V3.1}, with each group's search characteristics and ask them to predict the probability that a customer books the first-listed hotel under each ranking condition.

The complete data from Expedia's randomized experiment are not publicly available. The released sample includes only searches with at least one click and oversamples searches that resulted in a booking \citep[Section~3.2.3, p.~534, and endnote~14, p.~550]{ursu2018power}. After excluding observations with implausible hotel prices or implied tax rates and destinations with insufficient searches under either ranking method, we retain 166,039 searches covering approximately 4.5 million hotel listings from November 2012 through June 2013. In this sample, $91.7\%$ of searches under personalized ranking and $7.6\%$ under random ranking led to a booking at \emph{any} position. Because ranking can affect both clicks and bookings, the observed difference in first-position booking rates between the two rankings may differ from the corresponding causal effect in the original experiment. For our algorithmic evaluation, we use the full cleaned sample to define a common empirical benchmark, taking each group's observed difference in first-position booking rates as its reference contrast $\tau_k$. We use these fixed reference contrasts to compute the benchmark's oracle reward and evaluate all four methods in every replication. The resulting comparisons assess how effectively the methods recover targeting value from limited labeled data within this empirical benchmark.

\subsection{Search Groups and LLM Predictions}
\label{sec:expedia-groups}

In this section, we describe how we group Expedia searches using three
characteristics recorded in the data: the requested length of stay, the
booking window, and whether the search request includes children.
Combining the categories for length of stay, booking window, and presence
of children in Table~\ref{tab:scenario18-groups} gives
$3\times3\times2=18$ mutually exclusive groups of Expedia searches.

\begin{table}[!htbp]
\centering
\small
\begin{tabular}{p{0.28\textwidth}p{0.28\textwidth}p{0.34\textwidth}}
\toprule
Search characteristic & Recorded field & Categories \\
\midrule
Requested length of stay & \textnormal{tripLength} & 1 night; 2--3 nights; at least 4 nights \\
Booking window & \textnormal{searchWindow} & 0--7 days; 8--30 days; at least 31 days \\
Children in the request & \textnormal{reqChild} & No children; at least one child \\
\bottomrule
\end{tabular}
\caption{Search characteristics defining the 18 Expedia groups}
\label{tab:scenario18-groups}
\vspace{-0.2in}
\end{table}

For both the LLM prompts and the calibration models, we take the first
category in each row of Table~\ref{tab:scenario18-groups} as the
reference and represent group $k$ by five indicators,
$Z_k=\bigl(\mathbf{1}_{\text{2--3 nights}},\,
          \mathbf{1}_{\text{4+ nights}},\,
          \mathbf{1}_{\text{8--30 days}},\,
          \mathbf{1}_{\text{31+ days}},\,
          \mathbf{1}_{\text{children}}\bigr)^\top.$
For example, a two-night stay requested 12 days before check-in with
children gives $Z_k=(1,0,1,0,1)^\top$.

To evaluate targeting decisions, we compute the reference effect $\tau_k$
for each group $k$ as the full-sample booking rate under personalized ranking
minus the rate under randomized ranking. We weight each group by its
share $w_k$ of all searches in the sample.

Table~\ref{tab:scenario18-settings} summarizes the sampling and query
design. In each replication, we draw three labeled samples per group,
one for each sample size $N \in \{10,20,30\}$. For each labeled search,
we ask each LLM to predict the booking probability under the ranking
shown to the traveler. We subtract the prediction from the observed
booking outcome to obtain the prediction error. WGC uses these errors
to estimate a separate correction for each group, and CGC pools the same
errors to estimate a shared correction.

For the target queries, we ask each LLM for paired predictions under
personalized and randomized ranking for each group. We collect these pairs
once per replication and reuse them at all three sample sizes.
Appendix~\ref{sec:expedia-prompts} provides the prompts.

\begin{table}[!htbp]
\vspace{-0.1in}
\centering
\small
\begin{tabular}{@{}>{\raggedright\arraybackslash}p{0.35\linewidth}
                   >{\raggedright\arraybackslash}p{0.6\linewidth}@{}}
\toprule
Component & Setting \\
\midrule
Groups and searches & 18 fixed scenarios. \\
Scenario vector $Z_k$ & Five indicators for stay length, booking window, and the presence of children \\
Labeled searches per scenario & $N=10,20,30$ ($N/2$ per ranking, sampled with replacement) \\
Queries per scenario and replication & $J=100$ target pairs shared across sample sizes, one calibration call per sampled search at each $N$ \\
Replications & $T=50$ per model and sample size \\
Models & \textnormal{gpt-6-luna} and \textnormal{deepseek-v3-1} via OpenLux \\
Query settings & Temperature $0.3$ for both models. \\
Targeting rule & $\alpha=0.05$, $\tau_{\min}=0.1$ \\
Target responses per model & 180,000 (18 scenarios $\times$ 50 replications $\times$ 100 pairs $\times$ 2 rankings) \\
Calibration responses per model & 9,000 at $N=10$, 18,000 at $N=20$, and 27,000 at $N=30$ (54,000 total) \\
\bottomrule
\end{tabular}
\caption{Sampling and query design for the Expedia study}
\label{tab:scenario18-settings}
\vspace{-0.2in}
\end{table}

For each LLM in the Expedia study, we use linear calibration for WGC and compare linear and neural calibration for CGC. WGC fits the specification in Equation~\eqref{eq:h_WGC} separately for each search group. Within a group, \(Z_k\) is fixed, and the binary ranking indicator \(d\) is the only calibration input that varies. A regression with an intercept and \(d\) therefore estimates a separate mean prediction error for each of the two ranking conditions. 

CGC pools prediction errors across all 18 groups. Linear CGC uses Equation~\eqref{eq:h_CGC}, which includes \(d\), the five group indicators in \(Z_k\) defined in Table~\ref{tab:scenario18-groups}, and the interaction of each indicator with \(d\). Neural CGC uses the same inputs but allows the correction to depend more flexibly on combinations of group characteristics. We fit a single network with eight ReLU hidden units to predict the mean booking residual,
\[
h_\theta(d,Z_k)
=b_2+w_2^\top\operatorname{ReLU}\!\left(w_D d+W_Z Z_k+b_1\right).
\]
We train each network from a fixed initialization for 500 full-batch
Adam steps at a learning rate of $0.01$. The loss is mean squared error
plus $0.001$ times the sum of squared weights, excluding intercepts.
We generate 200 bootstrap samples by resampling labeled searches
within each group and ranking. For each sample, we re-estimate each
network's parameters using its original initialization. We estimate
each group's calibration variance as the sample variance of its 200
resulting corrections.

\subsection{Results}
\label{sec:expedia-results}

In this subsection, we compare the targeting performance of Only Human,
Only LLM, WGC, and CGC. We assess how much of the oracle reward each
method earns and how accurately it estimates the effect of normal
ranking on bookings.

Table~\ref{tab:scenario18-n30} reports performance with $N=30$ labeled
searches per group. Linear CGC achieves the highest mean optimality
ratio and decision accuracy for both LLMs, recovering $11.6\%$ of the
oracle reward with gpt-6-luna and $10.7\%$ with DeepSeek-V3.1. WGC
recovers $0.9\%$ and $1.1\%$, respectively, close to the $0.9\%$
achieved by Only Human. Only LLM has a mean optimality ratio of zero
with either model. The estimation metrics favor neural CGC, which
achieves the lowest MAE and RMSE for both LLMs. It recovers $6.9\%$
of the oracle reward with gpt-6-luna and $6.6\%$ with DeepSeek-V3.1. For both LLMs, selecting the calibration model by RMSE would favor
neural CGC, while selecting it by targeting reward would favor linear
CGC. A similar distinction arises in stochastic optimization, where
\citet{HeMak2023} show that the components that explain the most
variation in the data need not be the most valuable for the decision.

\begin{table}[!htbp]
\centering
\begin{threeparttable}
\small
\setlength{\tabcolsep}{4.1pt}
\begin{tabular}{@{}llrrrr@{}}
\toprule
Feedback source & Method & OR & Dec. acc. & MAE & RMSE \\
\midrule
Observed bookings & Only Human & 0.009 & 0.009 & 0.0737 & 0.0912 \\
\addlinespace[2pt]
gpt-6-luna & Only LLM & 0.000 & 0.000 & 0.1221 & 0.1231 \\
& WGC & 0.009 & 0.009 & 0.0736 & 0.0912 \\
 & Linear CGC & \textbf{0.116} & \textbf{0.096} & 0.0458 & 0.0548 \\
 & Neural CGC & 0.069 & 0.062 & \textbf{0.0383} & \textbf{0.0467} \\
 
\addlinespace[2pt]
DeepSeek-V3.1 & Only LLM & 0.000 & 0.000 & 0.1161 & 0.1174 \\
 & WGC & 0.011 & 0.011 & 0.0741 & 0.0915 \\
 & Linear CGC & \textbf{0.107} & \textbf{0.087} & 0.0457 & 0.0548 \\
 & Neural CGC & 0.066 & 0.062 & \textbf{0.0377} & \textbf{0.0459} \\

\bottomrule
\end{tabular}
\caption{Targeting performance on Expedia searches at $N=30$}
\label{tab:scenario18-n30}
\end{threeparttable}

\par\smallskip
\begin{minipage}{0.82\linewidth}
\footnotesize\raggedright
Means over 50 matched replications. Only Human uses the same
searches for both LLMs. Bold marks the best value for each metric
within each LLM, including the Only Human benchmark.
\end{minipage}
\vspace{-0.2in}
\end{table}

\begin{figure}[!htbp]
    \vspace{-0.2in}
    \centering
    \includegraphics[width=\linewidth]{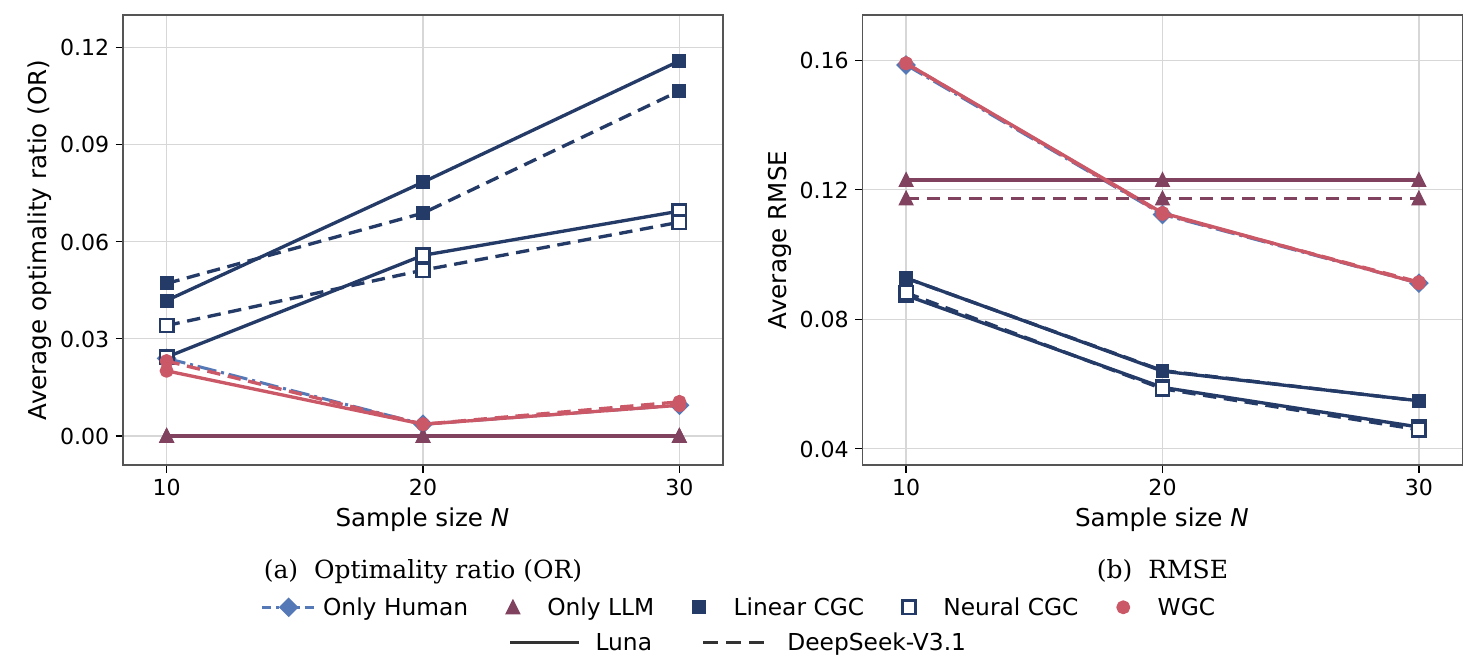}
    \caption{Optimality ratio and RMSE for Expedia searches}
    \label{fig:scenario18-results}
    \vspace{-0.1in}
\end{figure}

Figure~\ref{fig:scenario18-results} compares average OR and RMSE at
$N=10,20,30$. At each sample size, the main findings from
Table~\ref{tab:scenario18-n30} hold for both LLMs. Linear CGC has the
highest OR, neural CGC has the lowest RMSE, and WGC performs similarly
to Only Human on both metrics. As $N$ increases, both CGC specifications recover a larger share of
the oracle reward and achieve lower RMSE. 

\section{When Does CGC Improve Targeting? Evidence from Simulations}
\label{sec:synthetic-linear}

Section~\ref{sec:expedia-scenario18} shows that CGC can earn a higher targeting reward than WGC in the Expedia experiment. We now use simulations to examine when this advantage persists and when another method earns a higher reward.  Because we know each simulated group’s true treatment effect, we can calculate the total reward from the groups each method selects and compare these rewards as we vary one feature of the experiment at a time. After describing the simulation design, we first compare all four methods in two populations with different average treatment effects. We then examine how the value of pooling depends on the number of experimental participants per group, the noise in human outcomes and LLM predictions, and how much the required correction varies among groups with similar characteristics.

Our numerical study extends the comparison to settings where \(B_N \leq \bar{\sigma}_{\delta}\), beyond the scope of our theoretical guarantees. Each simulation replication represents a single randomized experiment
stratified across $K=100$ customer groups. In the baseline, each group
contributes $N=10$ experimental participants. Within each group, we
randomly assign five participants to treatment and the remaining five
to control. We draw one group characteristic $Z_k\sim\mathcal N(0,1)$
per group and one individual covariate $X_{k,i}\sim\mathcal N(0,1)$
per participant. We draw all group-specific coefficients once per
group. The draws of characteristics, coefficients, and noise terms
are mutually independent.

For participant $i$ in group $k$, we generate the observed outcome as
\[
    Y_{k,i}
    = a_k+b_kX_{k,i}+\tau_kD_{k,i}+\varepsilon_{k,i},
    \qquad i=1,\ldots,N,
    \qquad \varepsilon_{k,i}\sim\mathcal N(0,4^2).
\]
Here $a_k$ is the expected outcome under control for a participant
with $X_{k,i}=0$, $b_k$ gives the change in that expected outcome
per unit increase in $X_{k,i}$, and $\tau_k$ is the group's true
treatment effect. We draw these coefficients according to
\[
    a_k,b_k\sim\mathcal N(0,1),
    \qquad
    \tau_k\sim\mathcal N(\tau_0,3^2).
\]
We consider two populations of groups, one with mean treatment effect
$\tau_0=1$ and the other with $\tau_0=-1$. We
give each group equal weight $w_k=1/K$ and set the minimum worthwhile effect
to $\tau_{\min}=0$. The net gain $\Delta_k=\tau_k$ can therefore be
positive or negative in either population.

For a customer with covariate $X_{k,i}$ in group $k$, a single LLM
query under assignment $d\in\{0,1\}$ generates the prediction
\begin{equation}
    \widetilde Y_{k,i}(d)
    = a_{0k}+b_{0k}X_{k,i}+c_{0k}Z_k
      +(\tau_k+a_{1k}+c_{1k}Z_k)d+\eta_{k,i}(d).
    \label{eq:linear-llm}
\end{equation}
In the baseline, the LLM coefficients follow
\[
    a_{0k}\sim\mathcal N(1,1),\qquad
    b_{0k}\sim\mathcal N(0,1),\qquad
    c_{0k},c_{1k}\sim Unif(0,1),\qquad
    a_{1k}\sim\mathcal N(-6,2.5^2),\qquad \eta_{k,i}(d)\sim\mathcal N(0,2^2).
\]
In the baseline, the LLM understates
treatment effects by six units on average across groups. The mean bias
conditional on $Z_k=z$ is $-6+z/2$, so the group characteristic
explains part of the variation in LLM bias across groups.

To form the baseline calibration sample, we query the LLM once for
each experimental participant under the assigned condition and
subtract the prediction from the observed outcome. For the target sample, we independently
draw $J=100$ additional customers from each group. For each target
customer $j$, the treatment and control queries use the same customer
covariate $X^{\rm new}_{k,j}$ and group characteristic $Z_k$, with
independent noise draws for the two predictions.
Appendix~\ref{sec:synthetic-nonlinear} compares the same targeting
methods under a nonlinear LLM response model.

\begin{table}[!htbp]
\vspace{-0.1in}
\centering
\begin{threeparttable}
\small
\setlength{\tabcolsep}{5pt}
\begin{tabular}{@{}l rrrr @{\hspace{1.5em}} rrrr@{}}
\toprule
& \multicolumn{4}{c}{$\tau_0=1$}
& \multicolumn{4}{c}{$\tau_0=-1$} \\
\cmidrule(r){2-5}\cmidrule(l){6-9}
Method & OR & Dec. acc. & MAE & RMSE
       & OR & Dec. acc. & MAE & RMSE \\
\midrule
Only Human & 0.399 & 0.527 & 2.173 & 2.729
           & 0.297 & 0.693 & 2.172 & 2.730 \\
Only LLM   & 0.236 & 0.449 & 6.017 & 6.526
           & 0.155 & 0.658 & 6.020 & 6.527 \\
WGC        & 0.348 & 0.506 & 2.435 & 3.059
           & 0.253 & 0.684 & 2.441 & 3.068 \\
CGC        & \textbf{0.801} & \textbf{0.756} & \textbf{2.034} & \textbf{2.541}
           & \textbf{0.644} & \textbf{0.790} & \textbf{2.023} & \textbf{2.531} \\
\bottomrule
\end{tabular}
\caption{Targeting performance with linear LLM responses}
\label{tab:linear-results}
\end{threeparttable}
\vspace{-0.2in}
\end{table}
Table~\ref{tab:linear-results} shows that CGC captures \(80.1\%\) of the oracle reward when \(\tau_0=1\) and \(64.4\%\) when \(\tau_0=-1\), more than twice the share captured by Only Human in both settings. WGC improves on Only LLM but earns less than Only Human because each correction relies on just ten participants. By pooling prediction errors across \(100\) groups, CGC estimates the shared correction more precisely. It also achieves the highest decision accuracy and the lowest MAE and RMSE.

We next examine how the value of pooling prediction errors depends on how much the required correction varies across groups, how many experimental participants each group has, and how noisy the human outcomes and LLM predictions are. To vary the first factor, we draw \(c_{0k}\) and \(c_{1k}\) independently from \(U(0,1)\), \(U(-1,2)\), or \(U(-2,3)\). All three intervals are centered at \(1/2\), so widening the interval preserves the LLM’s mean treatment-effect bias while allowing groups with similar characteristics to need different corrections. For each \(N\in\{10,50,100\}\), Panel A varies the human outcome noise \(\sigma_\varepsilon\) from 4 to 6 with \(\sigma_\eta=2\), and Panel B varies the LLM prediction noise \(\sigma_\eta\) from 2 to 4 with \(\sigma_\varepsilon=4\). Table~\ref{tab:linear-local-precision} reports mean OR over 500 replications with \(K=100\) groups, \(J=100\) target customers per group, and \(\tau_0=1\).

\begin{table}[!htbp]
\vspace{-0.1in}
\centering
\begin{threeparttable}
\small
\setlength{\tabcolsep}{4pt}
\begin{tabular}{@{}lc rrr rrr rrr@{}}
\toprule
& & \multicolumn{3}{c}{$N=10$} & \multicolumn{3}{c}{$N=50$}
& \multicolumn{3}{c}{$N=100$} \\
\cmidrule(lr){3-5}\cmidrule(lr){6-8}\cmidrule(l){9-11}
$c_{0k},c_{1k}$ & SD & Only Human & WGC & CGC
& Only Human & WGC & CGC & Only Human & WGC & CGC \\
\midrule
\multicolumn{11}{@{}l}{\textbf{Panel A.} True response standard deviation $\sigma_\varepsilon$ (fixed $\sigma_\eta=2$)} \\
\addlinespace[2pt]
$U(0,1)$ & 4 & 0.399 & 0.348 & \textbf{0.801} & 0.786 & 0.733 & \textbf{0.825} & \textbf{0.884} & 0.844 & 0.820 \\
 & 5 & 0.306 & 0.279 & \textbf{0.793} & 0.695 & 0.649 & \textbf{0.823} & \textbf{0.827} & 0.791 & 0.819 \\
 & 6 & 0.244 & 0.227 & \textbf{0.783} & 0.607 & 0.573 & \textbf{0.821} & 0.763 & 0.730 & \textbf{0.818} \\
\addlinespace[3pt]
$U(-1,2)$ & 4 & 0.399 & 0.348 & \textbf{0.790} & 0.786 & 0.733 & \textbf{0.814} & \textbf{0.884} & 0.844 & 0.808 \\
 & 5 & 0.306 & 0.279 & \textbf{0.783} & 0.695 & 0.649 & \textbf{0.813} & \textbf{0.827} & 0.791 & 0.807 \\
 & 6 & 0.244 & 0.227 & \textbf{0.774} & 0.607 & 0.573 & \textbf{0.810} & 0.763 & 0.730 & \textbf{0.805} \\
\addlinespace[3pt]
$U(-2,3)$ & 4 & 0.399 & 0.348 & \textbf{0.772} & 0.786 & 0.733 & \textbf{0.796} & \textbf{0.884} & 0.844 & 0.789 \\
 & 5 & 0.306 & 0.279 & \textbf{0.764} & 0.695 & 0.649 & \textbf{0.794} & \textbf{0.827} & 0.791 & 0.788 \\
 & 6 & 0.244 & 0.227 & \textbf{0.757} & 0.607 & 0.573 & \textbf{0.792} & 0.763 & 0.730 & \textbf{0.787} \\
\midrule
\multicolumn{11}{@{}l}{\textbf{Panel B.} LLM response standard deviation $\sigma_\eta$ (fixed $\sigma_\varepsilon=4$)} \\
\addlinespace[2pt]
$U(0,1)$ & 2 & 0.399 & 0.348 & \textbf{0.801} & 0.786 & 0.733 & \textbf{0.825} & \textbf{0.884} & 0.844 & 0.820 \\
 & 3 & 0.399 & 0.303 & \textbf{0.783} & 0.786 & 0.674 & \textbf{0.810} & \textbf{0.884} & 0.799 & 0.805 \\
 & 4 & 0.399 & 0.255 & \textbf{0.761} & 0.786 & 0.608 & \textbf{0.790} & \textbf{0.884} & 0.741 & 0.787 \\
\addlinespace[3pt]
$U(-1,2)$ & 2 & 0.399 & 0.348 & \textbf{0.790} & 0.786 & 0.733 & \textbf{0.814} & \textbf{0.884} & 0.844 & 0.808 \\
 & 3 & 0.399 & 0.303 & \textbf{0.774} & 0.786 & 0.674 & \textbf{0.800} & \textbf{0.884} & 0.799 & 0.793 \\
 & 4 & 0.399 & 0.255 & \textbf{0.752} & \textbf{0.786} & 0.608 & 0.781 & \textbf{0.884} & 0.741 & 0.776 \\
\addlinespace[3pt]
$U(-2,3)$ & 2 & 0.399 & 0.348 & \textbf{0.772} & 0.786 & 0.733 & \textbf{0.796} & \textbf{0.884} & 0.844 & 0.789 \\
 & 3 & 0.399 & 0.303 & \textbf{0.757} & \textbf{0.786} & 0.674 & 0.781 & \textbf{0.884} & 0.799 & 0.776 \\
 & 4 & 0.399 & 0.255 & \textbf{0.738} & \textbf{0.786} & 0.608 & 0.764 & \textbf{0.884} & 0.741 & 0.760 \\
\bottomrule
\end{tabular}
\caption{Mean OR by human and LLM noise levels, coefficient distribution, and sample size}
\label{tab:linear-local-precision}
\begin{tablenotes}[flushleft]\footnotesize
\item $\sigma_\varepsilon$ and $\sigma_\eta$ are the standard deviations of the human
and LLM disturbances, respectively. Entries are means over 500 replications with
$K=100$, $J=100$, and $\tau_0=1$.
\end{tablenotes}
\end{threeparttable}
\vspace{-0.2in}
\end{table}

Table~\ref{tab:linear-local-precision} shows that CGC earns the highest mean OR in every setting with \(N=10\). Its mean OR rises as \(N\) increases from 10 to 50 and changes little from 50 to 100. Because CGC already pools prediction errors across all 100 groups, it gains less from additional participants per group than Only Human and WGC. In Panel A, a larger experimental sample allows Only Human to estimate each group’s treatment effect more precisely. At \(N=100\), Only Human overtakes CGC under all three coefficient distributions when human outcome noise is low or moderate (\(\sigma_\varepsilon=4\) or \(5\)), while CGC retains its lead when \(\sigma_\varepsilon=6\). In Panel B, noisier LLM responses make both the shared correction and each group’s average LLM-predicted treatment effect less precise, while Only Human’s mean OR stays constant at each \(N\). Therefore, Only Human can overtake CGC with fewer participants compared to Panel A. In particular, this occurs at \(N=50\) when \(\sigma_\eta\) rises from 2 to 4 under the two wider coefficient distributions, where even groups with similar characteristics can require substantially different corrections.

WGC earns a lower mean OR than Only Human in every setting in Table~\ref{tab:linear-local-precision}. In this simulation, Only Human uses the correct within-group linear specification and includes all covariates that determine the mean human outcome under treatment and control. The LLM therefore provides WGC with no additional information about within-group response patterns beyond what the firm’s regression already captures. Random variation in the LLM’s responses also makes both the group’s predicted treatment effect and its fitted correction noisier, reducing WGC’s targeting reward in these simulations. WGC could improve on Only Human when the LLM captures variation in customer responses that the firm cannot explain using its available experimental data. Even when LLM predictions add no information beyond the firm’s within-group regression, CGC can earn a higher targeting reward than Only Human by pooling prediction errors across groups to estimate the correction more precisely. This reduction in calibration variance is especially valuable when each group has few experimental participants and the required correction varies little among groups with similar characteristics.

In addition, Panel B shows that both WGC and CGC earn a higher mean OR as LLM response noise falls. During calibration, the firm can reduce this noise by querying the LLM \(M\) independent times rather than once for each participant under that participant’s assigned experimental condition.
Therefore, averaging \(M\) independent predictions  reduces the LLM contribution to the variance of that error from \(\sigma_\eta^2\) to \(\sigma_\eta^2/M\). For example, the change from \(\sigma_\eta=4\) to \(2\) in Panel B corresponds to averaging four independent queries for each prediction in both the calibration and target samples. Thus, repeating queries for experimental participants alone can still make the fitted correction more precise, allowing the firm to trade the cost of additional queries for potentially higher targeting rewards with the same experimental sample.

\section{Conclusion}\label{sec:conclusion}

An LLM can overstate the gain from an intervention by a similar amount in two customer groups even when deployment is worthwhile in only one. Cross-Group Calibration uses experimental outcomes from both groups to estimate that correction while preserving a separate targeting decision for each. Our analysis identifies when the precision gained from pooling outweighs the cost of the bias that can remain in individual groups. In our simulations, pooling improves targeting even when the firm correctly models customer responses but has few experimental participants per group. This advantage can persist as group samples grow when customer outcomes remain noisy.

Our theoretical guarantees apply to linear calibration. Extending them to nonlinear models would clarify when a more flexible correction can capture recurring LLM prediction errors reliably enough to improve targeting with limited experimental data. Our field evidence also comes from a single online intervention. Evaluating CGC in additional randomized experiments, particularly in offline settings where recruitment is costly, would help determine how consistently the gains from pooling extend across interventions and customer populations.

\bibliographystyle{informs2014} 
\bibliography{reference} 

\clearpage
\begin{APPENDICES}
\footnotesize
\renewcommand{\theHsection}{appendix.\Alph{section}}
\section{Proofs}
\label{app:cgc-proofs}

\setcounter{equation}{0}
\renewcommand{\theequation}{\thesection.\arabic{equation}}
\renewcommand{\theHequation}{appendix.\thesection.\arabic{equation}}

\renewcommand{\thelemma}{\thesection.\arabic{lemma}}
The proofs of both theorems rely on the following lemmas. Before stating the theorems, we introduce the notation and derive the algebraic identities used in all three proofs.

Under Assumptions~\ref{as:cgc-design} and~\ref{as:cgc-residual}, we can compute the sampling variance of each fitted correction in the balanced linear regression. Hold the group populations $\mathcal F_{1:K}$ fixed and take variances over repeated draws of the labeled samples. In group $k$, WGC fits the residual $R_{k,i}$ on an intercept and the binary assignment. Its fitted correction is the mean residual under treatment minus the mean residual under
control,
\[
 \bar R_{k,d}=\frac{2}{N}\sum_{i:D_{k,i}=d}R_{k,i}\quad(d=0,1),
 \qquad \widehat b_{Dk}=\bar R_{k,1}-\bar R_{k,0}.
\]
For each  $d\in \{0,1\}$, the observations with $D_{k,i} = d$ have $N/2$ independent errors with variance $\sigma_{R,Z_k}^2$.
The means $\bar R_{k,1}$ and $\bar R_{k,0}$  are independent conditional on the assignment, and their
expected difference is $-\delta_k$ for every balanced assignment. Hence
the sampling variance of $\widehat b_{Dk}$ and its estimate are
\[
 \begin{aligned}
 r_{Z_k}^2
 &=\frac{\sigma_{R,Z_k}^2}{N/2}+\frac{\sigma_{R,Z_k}^2}{N/2}
   =\frac{4\sigma_{R,Z_k}^2}{N},\\
 \widehat r_k^2
 &=\frac{2}{N}(s_{k,1}^2+s_{k,0}^2),\qquad
 s_{k,d}^2=\frac{1}{N/2-1}
   \sum_{i:D_{k,i}=d}(R_{k,i}-\bar R_{k,d})^2 .
 \end{aligned}
\]
Each $s_{k,d}^2$ is unbiased for $\sigma_{R,Z_k}^2$ under this conditioning.

Let $\gamma_0$ and $\gamma_1$ be the coefficient vectors for control and treatment, respectively. With regressors $\psi_k$ and $D_{k,i}\psi_k$, the pooled linear
predictor can be written as
\[
 \psi_k^\top\gamma_0+D_{k,i}\psi_k^\top(\gamma_1-\gamma_0)
 =\psi_k^\top\gamma_d
 \quad\text{when } D_{k,i}=d,\quad d\in\{0,1\}.
\]
The treatment and control regressions use the same design matrix $\Psi$ constructed from the experiment
information and hence the same projection $P$,
\[
 d_\psi=\dim(\psi_k),\qquad
 \Psi=(\psi_1,\ldots,\psi_K)^\top\in\mathbb R^{K\times d_\psi},
 \qquad P=(p_{k,k'})_{k,k'=1}^K=\Psi\Psi^\dagger ,
\]
where $\Psi^\dagger$ is the Moore--Penrose inverse. We use the Moore--Penrose inverse because $\Psi^\top\Psi$ can be singular with finitely many groups even when $\E[\psi_k\psi_k^\top]$ is nonsingular. When $\Psi^\top\Psi$ is invertible, the treatment and control coefficients and the projection matrix have the standard OLS expressions such as $P=\Psi(\Psi^\top\Psi)^{-1}\Psi^\top
$.

Fix a treatment status $d\in\{0,1\}$. For any candidate coefficient vector $\gamma_d$, its least-squares objective over the observations with $D_{k,i}=d$ decomposes as
\[
 \sum_k\sum_{i:D_{k,i}=d}(R_{k,i}-\psi_k^\top\gamma_d)^2
 =
 \sum_k\sum_{i:D_{k,i}=d}(R_{k,i}-\bar R_{k,d})^2
 +\frac N2\sum_k(\bar R_{k,d}-\psi_k^\top\gamma_d)^2 .
\]
The first term is constant in $\gamma_d$, and the second gives equal weight
to each group. Thus the fitted group means for treatment status $d$ are $P\bar{\boldsymbol R}_d$,
where $\bar{\boldsymbol R}_d=(\bar R_{1,d},\ldots,\bar R_{K,d})^\top$.
Let $\widehat\gamma_d$ denote the fitted arm coefficient vector. Subtracting
the fitted control mean from the fitted treatment mean gives the CGC correction,
\begin{subequations}
\begin{equation}
 \widehat b=\widehat\gamma_1-\widehat\gamma_0,\qquad
 \psi_k^\top\widehat b
 =\big[P(\bar{\boldsymbol R}_1-\bar{\boldsymbol R}_0)\big]_k
 =\sum_{k'=1}^K p_{k,k'}\widehat b_{Dk'}.
 \label{eq:balanced-pooled-contrast}
\end{equation}
The weight $p_{k,k'}$ specifies how much the local correction from group
$k'$ contributes to the fit for group $k$. These weights are determined by
the group characteristics $(Z_1,\ldots,Z_K)$. The local corrections
have independent sampling errors across groups by
Assumption~\ref{as:cgc-design}, so all cross-covariances in this sum
vanish. Its sampling variance $q_k$ and the estimate obtained by
substituting the local variance estimates are therefore
\begin{equation}
 q_k=\sum_{k'=1}^K p_{k,k'}^2 r_{Z_{k'}}^2,\qquad
 \widehat V_K^{\rm cal}(Z_k)
 =\sum_{k'=1}^K p_{k,k'}^2\widehat r_{k'}^2 .
 \label{eq:small-portfolio-se}
\end{equation}
We take the target and calibration samples to be independent conditional on the group populations. The target contrast and the fitted correction then have zero covariance. Using the estimated target variance
$\widehat V_k^{\rm LLM}$ from Equation \eqref{eq:target-contrast}, the full standard
error in Equation \eqref{eq:global-se} and its WGC counterpart are
\begin{equation}
 \widehat\se_k^{\rm CGC}
 =\sqrt{\widehat V_k^{\rm LLM}+\widehat V_K^{\rm cal}(Z_k)},
 \qquad
 \widehat\se_k^{\rm WGC}
 =\sqrt{\widehat V_k^{\rm LLM}+\widehat r_k^2}.
 \label{eq:balanced-rollout-se}
\end{equation}
\end{subequations}

\begin{lemma}[Sampling uncertainty in the pooled correction]
\label{lem:pooled-calibration-margin}
Suppose Assumptions~\ref{as:cgc-design} and~\ref{as:cgc-residual} hold.
Given the definition of $\widehat V_K^{\rm cal}(Z_k)$ in
Equation~\eqref{eq:small-portfolio-se}, we have
\[
 \sum_{k=1}^K w_k\sqrt{\widehat V_K^{\rm cal}(Z_k)}
 \xrightarrow{p} 0
 \qquad\text{as } K\to\infty.
\]
\end{lemma}

\noindent\textit{Proof.}
Fix any $\varepsilon>0$. Since
$\sum_{k=1}^K w_k\sqrt{\widehat V_K^{\rm cal}(Z_k)}$ is nonnegative,
Markov's inequality gives
\[
 \Pr\!\left(
   \sum_{k=1}^K w_k\sqrt{\widehat V_K^{\rm cal}(Z_k)}
   >\varepsilon
 \right)
 \le
 \frac{1}{\varepsilon}
 \E\!\left[
   \sum_{k=1}^K w_k\sqrt{\widehat V_K^{\rm cal}(Z_k)}
 \right].
\]
Because the weights are nonnegative and sum to one, we can apply the
concavity of the square root first to the weighted sum and then to its
expectation. This gives
\[
 0
 \le \E\!\left[\sum_k w_k\sqrt{\widehat V_K^{\rm cal}(Z_k)}\right]
 \le \E\!\left[\sqrt{\sum_k w_k\widehat V_K^{\rm cal}(Z_k)}\right]
 \le \sqrt{\E\!\left[\sum_k w_k\widehat V_K^{\rm cal}(Z_k)\right]}.
\]
Combining the two bounds yields
\[
 \Pr\!\left(
   \sum_{k=1}^K w_k\sqrt{\widehat V_K^{\rm cal}(Z_k)}
   >\varepsilon
 \right)
 \le
 \frac{1}{\varepsilon}
 \sqrt{\E\!\left[\sum_k w_k\widehat V_K^{\rm cal}(Z_k)\right]}.
\]
It therefore suffices to show that
$\E[\sum_k w_k\widehat V_K^{\rm cal}(Z_k)]\to 0$ as $K\to\infty$.

To evaluate this expectation, first condition on the population information
$\mathcal F_{1:K}$ from Assumption~\ref{as:cgc-design}. This fixes the
group characteristics $(Z_1,\ldots,Z_K)$ and hence the projection $P$.
The local variance estimate uses only labeled observations from group $k$.
By independence across groups and conditional unbiasedness of the sample
variances $s_{k,1}^2$ and $s_{k,0}^2$ in
Section~\ref{sec:large-portfolio},
\[
 \E[\widehat r_k^2\mid\mathcal F_{1:K}]
 =\E[\widehat r_k^2\mid\mathcal F_k]
 =\frac{2}{N}\bigl(\sigma_{R,Z_k}^2+\sigma_{R,Z_k}^2\bigr)
 =r_{Z_k}^2.
\]
Next average over the joint draw of the group populations
$\mathcal F_{1:K}$. Thus
$\E[\widehat r_k^2]=\E[r_{Z_k}^2]=(4/N)\E[\sigma_{R,Z_k}^2]<\infty$.
For the pooled correction, Equation~\eqref{eq:small-portfolio-se} gives
\[
 \E[\widehat V_K^{\rm cal}(Z_k)\mid\mathcal F_{1:K}]
 =\sum_{k'=1}^K p_{k,k'}^2\,
   \E[\widehat r_{k'}^2\mid\mathcal F_{1:K}]
 =q_k.
\]

The variances $q_k$ may differ across groups for a given realization
of $\mathcal F_{1:K}$. Since the groups are drawn independently from the
same distribution, relabeling them leaves their joint law unchanged.
Averaging over draws of the group populations therefore gives, for every
$k=1,\ldots,K$,
\[
 \E[\widehat V_K^{\rm cal}(Z_k)]
 =
 \underbrace{
   \E\!\left[
     \underbrace{
       \E[\widehat V_K^{\rm cal}(Z_k)\mid\mathcal F_{1:K}]
     }_{\text{calibration samples and assignments}}
   \right]
 }_{\text{group populations}}
 =\E[q_k]
 =\E[q_1].
\]
Since the group weights are deterministic and sum to one, both averages
reduce to the same number:
\[
 \begin{aligned}
 \E\!\left[\sum_{k=1}^K w_k\widehat V_K^{\rm cal}(Z_k)\right]
 &=\left(\sum_{k=1}^K w_k\right)\E[q_1]
   =\E[q_1],\\
 \E\!\left[\frac{1}{K}\sum_{k=1}^K\widehat V_K^{\rm cal}(Z_k)\right]
 &=\frac{1}{K}\sum_{k=1}^K\E[q_1]
   =\frac{K}{K}\E[q_1]
   =\E[q_1].
 \end{aligned}
\]

To bound $\E[q_1]$, consider the contribution
$p_{1,k'}^2 r_{Z_{k'}}^2$ of a fixed group $k'$ in
Equation~\eqref{eq:small-portfolio-se}.
Let $S$ be the identity matrix with rows $1$ and $k'$ interchanged.
Exchanging these two group labels changes the design matrix from $\Psi$
to $S\Psi$. Since $S^\top S=I_K$, the projection onto the column space
of $S\Psi$ is $SPS^\top$. Thus the rows and columns of $P$ are permuted
together, giving $(SPS^\top)_{1,k'}=p_{k',1}$. The same exchange places
group $1$ at position $k'$, so the local variance at that position
becomes $r_{Z_1}^2$.

By Assumption~\ref{as:cgc-design}, the group populations are iid,
so relabeling the groups leaves their joint distribution unchanged.
Consequently, for each fixed $k'$,
\[
 (p_{1,k'},r_{Z_{k'}}^2)
 \stackrel{d}{=}
 (p_{k',1},r_{Z_1}^2),
 \qquad
 \E[p_{1,k'}^2 r_{Z_{k'}}^2]
 =\E[p_{k',1}^2 r_{Z_1}^2].
\]
These expectations average over draws of the group populations.
For a given realization of the groups, the two products can differ.
Applying the expectation identity separately to each summand gives
the same factor $r_{Z_1}^2$ in every term. It can therefore be taken
outside the sum while remaining inside the expectation. Thus
\[
 \begin{aligned}
 \E[q_1]
 &=\sum_{k'=1}^K \E[p_{1,k'}^2 r_{Z_{k'}}^2]
   =\sum_{k'=1}^K \E[p_{k',1}^2 r_{Z_1}^2]\\
 &=\E\!\left[r_{Z_1}^2\sum_{k'=1}^K p_{k',1}^2\right]
   =\E[r_{Z_1}^2 p_{1,1}].
 \end{aligned}
\]
The last equality uses $P^\top P=P$, which gives
\[
 \sum_{k'=1}^K p_{k',1}^2
 =(P^\top P)_{1,1}
 =p_{1,1}.
\]

The diagonal entries of $P$ also have the same expectation.
Their sum is the rank, so
\[
 K\,\E[p_{1,1}]
 =\E\!\left[\sum_{k=1}^K p_{k,k}\right]
 =\E[\operatorname{rank}(P)]
 \le d_\psi.
\]
For any $L>0$, split the product at $r_{Z_1}^2=L$.
Using $0\le p_{1,1}\le 1$, we obtain
\[
 0\le \E[q_1]
 \le L\,\E[p_{1,1}]
     +\E[r_{Z_1}^2\mathbf 1\{r_{Z_1}^2>L\}]
 \le \frac{L d_\psi}{K}
     +\E[r_{Z_1}^2\mathbf 1\{r_{Z_1}^2>L\}].
\]
For fixed $L$, the first term tends to zero as $K\to\infty$.
The tail expectation tends to zero as $L\to\infty$ because
$\E[r_{Z_1}^2]<\infty$. Consequently, $\E[q_1]\to 0$.
Substituting this limit into the initial probability bound shows that
the weighted sum converges to zero in probability. \Halmos

\begin{lemma}[Weighted law of large numbers across groups]
\label{lem:weighted-group-law}
Let $T_k$ be the random variable with index $k$ and is independent and identically distributed across $k\in \mathcal{K}$,
with $\E|T_1|<\infty$. For each $\mathcal{K}$, take deterministic deployment
weights satisfying
\[
 w_k\ge0,\qquad \sum_{k=1}^K w_k=1,\qquad
 \max_{1\le k\le K}w_k\longrightarrow0\quad\text{as }K\to\infty.
\]
Then
\begin{equation}
 \sum_{k=1}^K w_kT_k\xrightarrow{p}\E[T_1].
 \label{eq:app-weighted-law}
\end{equation}
\end{lemma}

\noindent\textit{Proof.}
\textit{Step 1. Establish convergence for the truncated variables.}
Fix $L>0$ and define
\[
 T_k^{(L)}:=T_k\mathbf 1\{|T_k|\le L\}.
\]
The truncated variables are i.i.d. Since the weights are deterministic
and sum to one, the weighted average has mean
\[
 \E\!\left[\sum_{k=1}^K w_kT_k^{(L)}\right]
 =\sum_{k=1}^K w_k\E[T_k^{(L)}]
 =\E[T_1^{(L)}]\sum_{k=1}^K w_k
 =\E[T_1^{(L)}].
\]
Independence makes every cross-covariance zero. Since
$\Var(T_1^{(L)})\le\E[(T_1^{(L)})^2]\le L^2$, we obtain
\[
 \begin{aligned}
 \Var\!\left(\sum_{k=1}^K w_kT_k^{(L)}\right)
 &=\sum_{k=1}^K w_k^2\Var(T_k^{(L)})
 =\Var(T_1^{(L)})\sum_{k=1}^K w_k^2\\
 &\le L^2\sum_{k=1}^K w_k^2
 \le L^2\left(\max_{k\le K}w_k\right)\sum_{k=1}^K w_k
 =L^2\max_{k\le K}w_k.
 \end{aligned}
\]
Fix $\varepsilon>0$. On the event that the weighted average differs
from its mean by more than $\varepsilon$, its squared deviation exceeds
$\varepsilon^2$. Taking expectations gives Chebyshev's inequality for
this average,
\[
 \begin{aligned}
 &\Pr\!\left(
   \left|\sum_{k=1}^K w_kT_k^{(L)}-\E[T_1^{(L)}]\right|
   >\varepsilon
 \right)\\
 &\quad=\Pr\!\left(
   \left(\sum_{k=1}^K w_kT_k^{(L)}-\E[T_1^{(L)}]\right)^2
   >\varepsilon^2
 \right)\\
 &\quad\le
 \frac{\Var\!\left(\sum_{k=1}^K w_kT_k^{(L)}\right)}
      {\varepsilon^2}
 \le
 \frac{L^2}{\varepsilon^2}\max_{k\le K}w_k.
 \end{aligned}
\]
For fixed $L$ and $\varepsilon$, the upper bound tends to zero as
$K\to\infty$ because $\max_{k\le K}w_k\to0$. Hence
$\sum_{k=1}^K w_kT_k^{(L)}\xrightarrow{p}\E[T_1^{(L)}]$ for every
fixed $L$.

\noindent\textit{Step 2. Bound the error from removing the truncation.}
To return to $T_k$, add and subtract both the truncated average and its
mean to obtain
\[
 \begin{aligned}
 \sum_{k=1}^K w_kT_k-\E[T_1]
 ={}&\left(\sum_{k=1}^K w_kT_k^{(L)}-\E[T_1^{(L)}]\right)\\
 &+\sum_{k=1}^K w_k(T_k-T_k^{(L)})
   +\left(\E[T_1^{(L)}]-\E[T_1]\right).
 \end{aligned}
\]
Taking absolute values and using $w_k\ge0$ gives
\[
 \left|\sum_{k=1}^K w_kT_k-\E[T_1]\right|
 \le
 \left|\sum_{k=1}^K w_kT_k^{(L)}-\E[T_1^{(L)}]\right|
 +\sum_{k=1}^K w_k|T_k-T_k^{(L)}|
 +\left|\E[T_1^{(L)}]-\E[T_1]\right|.
\]
The last two terms account for truncation in the sample and in the
population mean. Since
$|T_k-T_k^{(L)}|=|T_k|\mathbf 1\{|T_k|>L\}$,
identical distributions and $\sum_k w_k=1$ give
\[
 \begin{aligned}
 \E\!\left[\sum_{k=1}^K w_k|T_k-T_k^{(L)}|\right]
 &=\sum_{k=1}^K w_k\E[|T_k|\mathbf 1\{|T_k|>L\}]\\
 &=\left(\sum_{k=1}^K w_k\right)\E[|T_1|\mathbf 1\{|T_1|>L\}]
 =\E[|T_1|\mathbf 1\{|T_1|>L\}].
 \end{aligned}
\]
For the population mean, the triangle inequality gives
\[
 \left|\E[T_1^{(L)}]-\E[T_1]\right|
 =\left|\E[T_1\mathbf 1\{|T_1|>L\}]\right|
 \le \E[|T_1|\mathbf 1\{|T_1|>L\}].
\]

\noindent\textit{Step 3. Combine the bounds and take the limits.}
If the original average differs from $\E[T_1]$ by more than $\varepsilon$,
then either the centered truncated average exceeds $\varepsilon/2$ in
absolute value or the two truncation errors together exceed
$\varepsilon/2$. The union bound gives
\[
 \begin{aligned}
 \Pr\!\left(\left|\sum_{k=1}^K w_kT_k-\E[T_1]\right|>\varepsilon\right)
 &\le \Pr\!\left(
   \left|\sum_{k=1}^K w_kT_k^{(L)}-\E[T_1^{(L)}]\right|
   >\frac{\varepsilon}{2}\right)\\
 &\quad+\Pr\!\left(
   \sum_{k=1}^K w_k|T_k-T_k^{(L)}|
   +\left|\E[T_1^{(L)}]-\E[T_1]\right|>\frac{\varepsilon}{2}
 \right).
 \end{aligned}
\]
For the first probability, the Chebyshev bound in Step~1 with threshold
$\varepsilon/2$ gives $4L^2\max_{k\le K}w_k/\varepsilon^2$.
For the second, apply Markov's inequality to the nonnegative sum of
the two truncation errors, then substitute the bounds from Step~2 to obtain
\[
 \begin{aligned}
 &\Pr\!\left(
   \sum_{k=1}^K w_k|T_k-T_k^{(L)}|
   +\left|\E[T_1^{(L)}]-\E[T_1]\right|>\frac{\varepsilon}{2}
 \right)\\
 &\quad\le\frac{2}{\varepsilon}\left(
   \E\!\left[\sum_{k=1}^K w_k|T_k-T_k^{(L)}|\right]
   +\left|\E[T_1^{(L)}]-\E[T_1]\right|\right)\\
 &\quad\le\frac{4}{\varepsilon}\E[|T_1|\mathbf 1\{|T_1|>L\}].
 \end{aligned}
\]
Combining the two probability bounds gives
\[
 \Pr\!\left(\left|\sum_{k=1}^K w_kT_k-\E[T_1]\right|>\varepsilon\right)
 \le\frac{4L^2}{\varepsilon^2}\max_{k\le K}w_k
       +\frac{4}{\varepsilon}\E[|T_1|\mathbf 1\{|T_1|>L\}].
\]
First hold $L$ fixed and let $K\to\infty$. The weight condition
eliminates the first term, so
\[
 \limsup_{K\to\infty}
 \Pr\!\left(
   \left|\sum_{k=1}^K w_kT_k-\E[T_1]\right|>\varepsilon
 \right)
 \le \frac{4}{\varepsilon}\E[|T_1|\mathbf 1\{|T_1|>L\}].
\]
Now let $L\to\infty$. The variable $|T_1|\mathbf 1\{|T_1|>L\}$
converges to zero almost surely and is bounded by the integrable
variable $|T_1|$. By dominated convergence,
\[
 \lim_{L\to\infty}\E[|T_1|\mathbf 1\{|T_1|>L\}]=0.
\]
The preceding $\limsup$ is therefore zero. Since probabilities are
nonnegative, for every $\varepsilon>0$ we have
\[
 \lim_{K\to\infty}
 \Pr\!\left(\left|\sum_{k=1}^K w_kT_k-\E[T_1]\right|>\varepsilon\right)=0.
\]
This proves Equation~\eqref{eq:app-weighted-law} for the original
variables $T_k$, with $\E[T_1]=\E[T_k]$ for every $k$. \Halmos

\subsection{Proof of Theorem~\ref{thm:cgc-finite}}
\label{app:cgc-finite}

Fix the number of labeled users $N$ and the number of target pairs
$J\ge2$ per group, and let the number of groups $K$ tend to infinity.
For $H\in\{\mathrm{CGC},\mathrm{WGC}\}$, define the targeting loss in
group $k$ as the difference between the oracle gain and the gain earned by $H$,
\[
 \ell_k^H:=\Delta_k^+-\Delta_k A_k^H.
\]
Step~1 derives the distribution of the local calibration error, bounds the
target-query error and its standard error, and shows how group averages
behave under the deployment weights. Step~2 uses the pooled regression
to bound CGC's loss. Step~3 bounds the gains WGC forgoes on profitable
groups. Step~4 compares the two losses to obtain the condition on $J$.

\noindent\textit{\textbf{Step 1. Derive the sampling results used in the
reward comparison.}}
Under Assumptions~\ref{as:cgc-design} and~\ref{as:cgc-residual}, there are
$N/2$ labeled users under each assignment. Within group $k$, the fitted
treatment coefficient is the difference between the two residual means.
Substituting $R_{k,i}=\alpha_k-\delta_kD_{k,i}+e_{k,i}$ gives
\[
 \widehat b_{Dk}+\delta_k
 =\bar R_{k,1}-\bar R_{k,0}+\delta_k
 =\frac{2}{N}\left(\sum_{i:D_{k,i}=1}e_{k,i}
                   -\sum_{i:D_{k,i}=0}e_{k,i}\right).
\]
Given $\mathcal F_k$ and the assignment, the two sums use disjoint sets
of independent, centered Gaussian errors. Each sum has variance
$(N/2)\sigma_{R,Z_k}^2$, so their scaled difference is centered Gaussian
with variance $(2/N)^2(N/2+N/2)\sigma_{R,Z_k}^2=4\sigma_{R,Z_k}^2/N$.
Every balanced assignment gives this same distribution. Averaging over
the assignment therefore yields
\[
 (\widehat b_{Dk}+\delta_k)\mid\mathcal F_k\sim N(0,r_{Z_k}^2),
 \qquad r_{Z_k}^2=\frac{4\sigma_{R,Z_k}^2}{N}.
\]
We use its conditional mean for the pooled fit and its lower tail for
WGC's targeting decision.

For the paired contrast $U_{k,j}$ in Assumption~\ref{as:cgc-finite},
write the target average, its error, and the variance of a single pair as
\[
 \widehat\tau_k^{\rm LLM}
 =\frac{1}{J}\sum_{j=1}^J U_{k,j},
 \qquad
 u_k:=\widehat\tau_k^{\rm LLM}-(\tau_k+\delta_k),
 \qquad
 \omega_k^2:=\Var(U_{k,j}\mid\mathcal F_k)\le s^2.
\]
First fix the population information $\mathcal F_k$ for group $k$ and
average over its $J$ target pairs. These draws are independent with
common mean $\tau_k+\delta_k$, so
\[
 \E[u_k\mid\mathcal F_k]=0,
 \qquad
 \E[u_k^2\mid\mathcal F_k]
 =\frac{1}{J^2}\sum_{j=1}^J\Var(U_{k,j}\mid\mathcal F_k)
 =\frac{\omega_k^2}{J}.
\]
The targeting rule uses the estimated variance of the average in
\eqref{eq:target-contrast}. Expanding the sample sum of squares around
the population mean gives
\[
 \begin{aligned}
 J(J-1)\widehat V_k^{\rm LLM}
 &=\sum_{j=1}^J
   (U_{k,j}-\widehat\tau_k^{\rm LLM})^2\\
 &=\sum_{j=1}^J(U_{k,j}-\tau_k-\delta_k)^2-Ju_k^2.
 \end{aligned}
\]
The two terms on the last line have conditional expectations
$J\omega_k^2$ and $\omega_k^2$, respectively. Dividing their difference
by $J(J-1)$ gives
$\E[\widehat V_k^{\rm LLM}\mid\mathcal F_k]=\omega_k^2/J$.

The sign of $u_k$ matters for targeting. A negative error can cause the
firm to forgo the intervention in a group where it would be profitable,
and a positive error can lead the firm to target a group where the
intervention would incur a loss. For any scalar $x$, write
$x^+:=\max\{x,0\}$ and $x^-:=\max\{-x,0\}$. Since $u_k=u_k^+-u_k^-$
is conditionally centered, the two parts have the same conditional mean.
Their sum is $|u_k|$. Cauchy--Schwarz for the first bound and concavity
of the square root for the second now give
\begin{equation}
 \begin{aligned}
 \E[u_k^+\mid\mathcal F_k]
 =\E[u_k^-\mid\mathcal F_k]
 &=\tfrac12\E[|u_k|\mid\mathcal F_k]
 \le\tfrac12\sqrt{\E[u_k^2\mid\mathcal F_k]}
 \le\frac{s}{2\sqrt J},\\
 \E\!\left[
   \sqrt{\widehat V_k^{\rm LLM}}\,\middle|\,\mathcal F_k
 \right]
 &\le\sqrt{\E[\widehat V_k^{\rm LLM}\mid\mathcal F_k]}
 \le\frac{s}{\sqrt J}.
 \end{aligned}
 \label{eq:app-finite-query-moments}
\end{equation}

\noindent\textit{\textbf{Step 2. Upper-bound the targeting loss under
CGC.}}
Adding the pooled correction to the target average gives
\[
 \begin{aligned}
 \widehat\tau_k^{\rm CGC}-\tau_{\min}
 &=\widehat\tau_k^{\rm LLM}+\psi_k^\top\widehat b-\tau_{\min}\\
 &=\Delta_k+(\delta_k-\psi_k^Ta)
          +(\psi_k^Ta+\psi_k^\top\widehat b)+u_k.
 \end{aligned}
\]
Since $\psi_k^Ta=\E[\delta_k\mid Z_k]$, applying the conditional mean
correction $-\psi_k^Ta$ leaves group $k$ with bias
$\delta_k-\psi_k^Ta$. CGC estimates this correction by
$\psi_k^\top\widehat b$, so its estimation error is
$\psi_k^\top\widehat b-(-\psi_k^Ta)
=\psi_k^Ta+\psi_k^\top\widehat b$.

Under Equation~\eqref{eq:balanced-rollout-se}, the confidence margin
includes the sampling variances of both the target average and the fitted
correction. Since $\sqrt{x+y}\le\sqrt{x}+\sqrt{y}$ for $x,y\ge0$,
\[
 z_{1-\alpha/2}\widehat\se_k^{\rm CGC}
 =z_{1-\alpha/2}
  \sqrt{\widehat V_k^{\rm LLM}+\widehat V_K^{\rm cal}(Z_k)}
 \le z_{1-\alpha/2}
     \left(
       \sqrt{\widehat V_k^{\rm LLM}}
       +\sqrt{\widehat V_K^{\rm cal}(Z_k)}
     \right).
\]

\begin{enumerate}
\item[(a)] \textbf{CGC leaves a group with positive net gain untargeted.}
If $\Delta_k>0$ and $A_k^{\rm CGC}=0$, the loss is $\Delta_k$ and the
estimated net gain is at most the margin. Substituting the decomposition
above and using $-u_k\le u_k^-$ gives
\[
 \begin{aligned}
 \ell_k^{\rm CGC}=\Delta_k
 &\le z_{1-\alpha/2}\widehat\se_k^{\rm CGC}
     -(\delta_k-\psi_k^Ta)-(\psi_k^Ta+\psi_k^\top\widehat b)-u_k\\
 &\le z_{1-\alpha/2}\widehat\se_k^{\rm CGC}
     +|\delta_k-\psi_k^Ta|
     +|\psi_k^Ta+\psi_k^\top\widehat b|
     +u_k^-.
 \end{aligned}
\]

\item[(b)] \textbf{CGC targets a group with negative net gain.}
If $\Delta_k<0$ and $A_k^{\rm CGC}=1$, the estimated net gain exceeds
the nonnegative margin. Rearranging and using $u_k\le u_k^+$ gives
\[
 \begin{aligned}
 \ell_k^{\rm CGC}=-\Delta_k
 &<(\delta_k-\psi_k^Ta)+(\psi_k^Ta+\psi_k^\top\widehat b)+u_k
   -z_{1-\alpha/2}\widehat\se_k^{\rm CGC}\\
 &\le |\delta_k-\psi_k^Ta|
     +|\psi_k^Ta+\psi_k^\top\widehat b|
     +u_k^+.
 \end{aligned}
\]
\end{enumerate}

When CGC agrees with the oracle, or when $\Delta_k=0$, the loss is zero.
Thus the sum of the two absolute calibration terms, the margin, and
$u_k^-\mathbf 1\{\Delta_k>0\}+u_k^+\mathbf 1\{\Delta_k<0\}$
bounds the loss in every case. Multiplying by $w_k\ge0$, summing, and
applying the margin bound gives
\[
 \begin{aligned}
 \sum_k w_k\ell_k^{\rm CGC}\le{}&
   \sum_k w_k|\delta_k-\psi_k^Ta|
   +\sum_k w_k|\psi_k^Ta+\psi_k^\top\widehat b|
   +z_{1-\alpha/2}\sum_k w_k\sqrt{\widehat V_K^{\rm cal}(Z_k)}\\
 &+\sum_k w_k\left(
      u_k^-\mathbf 1\{\Delta_k>0\}
     +u_k^+\mathbf 1\{\Delta_k<0\}
     +z_{1-\alpha/2}\sqrt{\widehat V_k^{\rm LLM}}
   \right).
 \end{aligned}
\]
Consider the first term in the bound. By Assumption~\ref{as:cgc-bias},
$\delta_k-\psi_k^\top a$ has conditional mean zero and conditional
variance $\sigma_{\delta,Z_k}^2$ given $Z_k$. Consequently,
\[
 \E|\delta_k-\psi_k^\top a|
 \le \sqrt{\E[(\delta_k-\psi_k^\top a)^2]}
 =\sqrt{\E[\sigma_{\delta,Z_k}^2]}
 \le\bar\sigma_\delta,
 \qquad
 \bar\sigma_\delta=\operatorname{ess\,sup}_z\sigma_{\delta,z}.
\]
Applying Lemma \ref{lem:weighted-group-law} to
$T_k=|\delta_k-\psi_k^\top a|$ bounds the first term by
$\bar\sigma_\delta+o_p(1)$.

For the second term, we derive the probability limit of the pooled
coefficient. The treatment and control regressions use the same group
design matrix $\Psi$ with rows $\psi_k^\top$. Each regression uses
$N/2$ labeled observations per group, so its normal equation is
$\Psi^\top\Psi\,\widehat\gamma_d=\Psi^\top\bar{\boldsymbol R}_d$
for $d\in\{0,1\}$. Subtracting the control equation from the treatment
equation and using $\widehat b=\widehat\gamma_1-\widehat\gamma_0$ gives
\[
 \left(\frac1K\sum_{k=1}^K\psi_k\psi_k^\top\right)\widehat b
 =\frac1K\sum_{k=1}^K\psi_k(\bar R_{k,1}-\bar R_{k,0})
 =\frac1K\sum_{k=1}^K\psi_k\widehat b_{Dk}.
\]
Step~1 gives $\E[\widehat b_{Dk}\mid\mathcal F_k]=-\delta_k$ and
$\E[\widehat b_{Dk}^2\mid\mathcal F_k]=\delta_k^2+r_{Z_k}^2$.
Conditioning first on $\mathcal F_k$ and then on $Z_k$ therefore gives
\[
 \E[\widehat b_{Dk}\mid Z_k]=-\E[\delta_k\mid Z_k]=-\psi_k^\top a,
 \qquad
 \E[\psi_k\widehat b_{Dk}]=-\E[\psi_k\psi_k^\top]a.
\]
The moments used here are finite. By Assumption~\ref{as:cgc-design},
$\delta_k$ is the difference between the group mean LLM contrast and
$\tau_k$, both of which have finite second moments. Also
$\E[r_{Z_k}^2]=(4/N)\E[\sigma_{R,Z_k}^2]<\infty$ by
Assumption~\ref{as:cgc-residual}. Thus
$\E[\widehat b_{Dk}^2]=\E[\delta_k^2+r_{Z_k}^2]<\infty$.
Since $\E\|\psi_k\|^2<\infty$, Cauchy--Schwarz gives
$\E[\|\psi_k\|\,|\widehat b_{Dk}|]<\infty$.

Apply Lemma~\ref{lem:weighted-group-law} with equal weights $1/K$ to
each entry of the matrix and vector in the normal equation. The
dimension of $\psi_k$ is fixed, so both sample averages converge jointly
to their population counterparts,
\[
 \frac{1}{K}\sum_{k=1}^K \psi_k\psi_k^\top
 \xrightarrow{p} \E[\psi_k\psi_k^\top],
 \qquad
 \frac{1}{K}\sum_{k=1}^K \psi_k\widehat b_{Dk}
 \xrightarrow{p} -\E[\psi_k\psi_k^\top]a.
\]
The limiting matrix is nonsingular by Assumption~\ref{as:cgc-design}.
Hence the sample matrix is invertible with probability tending to one.
Solving the normal equation on this event and using continuity of
matrix inversion yields $\widehat b\xrightarrow{p}-a$. Returning to
the deployment weights gives
\[
 0
 \le \sum_k w_k\bigl|\psi_k^\top a+\psi_k^\top\widehat b\bigr|
 \le \|\widehat b+a\|\sum_k w_k\|\psi_k\|
 \xrightarrow{p}0.
\]
Since $\widehat b\xrightarrow{p}-a$, the coefficient error
$\|\widehat b+a\|$ converges to zero in probability. By
Lemma~\ref{lem:weighted-group-law} with $T_k=\|\psi_k\|$,
the weighted sum $\sum_k w_k\|\psi_k\|$ converges in probability
to the finite mean $\E\|\psi_1\|$. Their product therefore converges
to zero in probability, which establishes that the weighted error
in the fitted mean correction vanishes. The CGC loss bound also includes the contribution of calibration
uncertainty to the targeting threshold. Since $z_{1-\alpha/2}$ is fixed,
Lemma~\ref{lem:pooled-calibration-margin} gives
$z_{1-\alpha/2}\sum_k w_k\sqrt{\widehat V_K^{\rm cal}(Z_k)}
 \xrightarrow{p}0$.

It remains to bound the contribution of the target queries. For the last line, conditioning on $\mathcal F_k$ fixes the sign of
$\Delta_k$. At most one indicator can equal one. By
Equation~\eqref{eq:app-finite-query-moments},
\[
 \begin{aligned}
 &\E\!\left[
   u_k^-\mathbf 1\{\Delta_k>0\}
   +u_k^+\mathbf 1\{\Delta_k<0\}
   \mid\mathcal F_k
 \right]\\
 &\quad=
   \mathbf 1\{\Delta_k>0\}\E[u_k^-\mid\mathcal F_k]
   +\mathbf 1\{\Delta_k<0\}\E[u_k^+\mid\mathcal F_k]
 \le\frac{s}{2\sqrt J}.
 \end{aligned}
\]
The conditional mean of the target margin is at most
$z_{1-\alpha/2}s/\sqrt J$ by the same equation. Averaging over group
populations preserves both bounds. The parenthesized quantity in the
last weighted sum is therefore integrable and depends only on its own
group block. By Lemma A.2 applied to this quantity, that sum converges
in probability to its expectation. Combining the two lines gives
\begin{equation}
 \sum_k w_k\ell_k^{\rm CGC}
 \le \bar\sigma_\delta
 +\left(\tfrac12+z_{1-\alpha/2}\right)\frac{s}{\sqrt J}
 +o_p(1).
 \label{eq:app-finite-cgc-loss}
\end{equation}

\noindent\textit{\textbf{Step 3. Lower-bound the gains WGC misses with
finite target queries.}}
WGC uses the same target average and its own local correction. Its
estimated net gain is
\[
 \widehat\tau_k^{\rm WGC}-\tau_{\min}
 =\widehat\tau_k^{\rm LLM}+\widehat b_{Dk}-\tau_{\min}
 =\Delta_k+(\widehat b_{Dk}+\delta_k)+u_k.
\]
For a profitable group ($\Delta_k>0$), WGC forgoes the gain $\Delta_k$
whenever this estimate is nonpositive, since its targeting threshold
is nonnegative. Fix $\mathcal F_k$ and the realized target error $u_k$.
Under the conditional independence of the target and calibration samples
used in Equation~\eqref{eq:balanced-rollout-se}, conditioning on $u_k$
preserves the $N(0,r_{Z_k}^2)$ law of the local calibration error
$\widehat b_{Dk}+\delta_k$ derived in Step~1.
It follows that
\[
\begin{aligned}
 \E[\ell_k^{\rm WGC}\mid\mathcal F_k,u_k]
 &\ge \Delta_k^+\Pr\!\left(
    \widehat b_{Dk}+\delta_k\le-\Delta_k-u_k
       \,\middle|\,\mathcal F_k,u_k\right)\\
 &=\Delta_k^+\Phi\!\left(-\frac{\Delta_k+u_k}{r_{Z_k}}\right).
\end{aligned}
\]
The inequality also holds for $\Delta_k\le0$, since then $\Delta_k^+=0$.

We compare this lower bound with its value at $u_k=0$. For $\Delta_k>0$,
write $x=\Delta_k/r_{Z_k}$ and let $\phi$ be the standard normal density.
If $u_k\le0$, the lower bound can only increase. If $u_k>0$, the decrease
satisfies
\[
\begin{aligned}
 \Delta_k\!\left[\Phi(-x)-\Phi\!\left(-x-\frac{u_k}{r_{Z_k}}\right)\right]
 &=\Delta_k\int_x^{x+u_k/r_{Z_k}}\phi(t)\,dt\\
 &\le\frac{\Delta_k}{r_{Z_k}}\phi(x)u_k
 =x\phi(x)u_k\le u_k.
\end{aligned}
\]
The first inequality uses the fact that $\phi$ is decreasing on
$[0,\infty)$, and the last uses
$\sup_{x\ge0}x\phi(x)=1/\sqrt{2\pi e}<1$. Thus the decrease is at most
$u_k^+$ in every case. Averaging over $u_k$ and applying the one-sided
moment bound in Equation~\eqref{eq:app-finite-query-moments} gives
\[
 \E[\ell_k^{\rm WGC}\mid\mathcal F_k]
 \ge \Delta_k^+\Phi\!\left(-\frac{\Delta_k}{r_{Z_k}}\right)
       -\E[u_k^+\mid\mathcal F_k]
 \ge \Delta_k^+\Phi\!\left(-\frac{\Delta_k}{r_{Z_k}}\right)
       -\frac{s}{2\sqrt J}.
\]
Since $r_{Z_k}=2\sigma_{R,Z_k}/\sqrt N$, the first term averages over
group populations to
\[
 B_N
 :=\E\!\left[\Delta_k^+\Phi\!\left(
       -\frac{\sqrt N\,\Delta_k}{2\sigma_{R,Z_k}}\right)\right].
\]
The WGC loss is a function of one group block and satisfies
$0\le\ell_k^{\rm WGC}\le|\Delta_k|$, which has finite expectation.
Applying Step~1 with $T_k=\ell_k^{\rm WGC}$ gives
\[
 \sum_k w_k\ell_k^{\rm WGC}
 =\E[\ell_k^{\rm WGC}]+o_p(1)
 \ge B_N-\frac{s}{2\sqrt J}+o_p(1).
\]

\noindent\textit{\textbf{Step 4. Compare the two losses and obtain the
query threshold.}}
Subtract the CGC upper bound in Equation~\eqref{eq:app-finite-cgc-loss}
from the WGC lower bound in Step~3. Keeping the two query contributions
separate gives
\[
 \begin{aligned}
 \sum_k w_k(\ell_k^{\rm WGC}-\ell_k^{\rm CGC})
 &\ge
 \left(B_N-\frac{s}{2\sqrt J}\right)
 -\left(
   \bar\sigma_\delta
   +\left(\tfrac12+z_{1-\alpha/2}\right)\frac{s}{\sqrt J}
  \right)
 +o_p(1)\\
 &=B_N-\bar\sigma_\delta
   -(1+z_{1-\alpha/2})\frac{s}{\sqrt J}+o_p(1).
 \end{aligned}
\]

Under the condition of 
\[
 B_N-\bar\sigma_\delta
 >(1+z_{1-\alpha/2})\frac{s}{\sqrt J}.
\]
For fixed $N$ and $J$, this positive gap is constant as $K$ grows.
With probability tending to one, the $o_p(1)$ remainder in the reward
bound has absolute value less than half this gap. Finally, subtracting
the two losses cancels the common oracle gain in each group, giving
$\ell_k^{\rm WGC}-\ell_k^{\rm CGC}=\Delta_k(A_k^{\rm CGC}-A_k^{\rm WGC})$.
The definition of targeting reward then gives
\[
 \Pr\!\left(
   \Pi_K(\widehat{\mathcal A}_{\rm CGC})
   -\Pi_K(\widehat{\mathcal A}_{\rm WGC})
   =\sum_k w_k(\ell_k^{\rm WGC}-\ell_k^{\rm CGC})
   >0
 \right)\to1.
\]
With infinitely many LLM query pairs, each group's mean LLM contrast
is known, so $u_k=0$ and $\widehat V_k^{\rm LLM}=0$. Step~2 then gives
$\sum_k w_k\ell_k^{\rm CGC}\leq\bar\sigma_\delta+o_p(1)$, and Step~3
gives $\sum_k w_k\ell_k^{\rm WGC}\geq B_N+o_p(1)$. Subtracting CGC's
loss from WGC's loss gives a realized reward gain of at least
$B_N-\bar\sigma_\delta+o_p(1)$. Thus, if $B_N>\bar\sigma_\delta$,
the probability that CGC earns a higher total targeting reward
approaches one as $K$ grows.
\Halmos

\subsection{Proof of Theorem~\ref{thm:finite-pool}}
\label{app:finite-pool}

Fix $K$, $N$, and $J$, and condition on the observed group
characteristics $\boldsymbol Z$. This fixes the projection weights
$p_{k,k'}$ and the group weights $w_k$. We first identify the error in
CGC's fitted correction and use it to bound the reward CGC can lose.
For WGC, we calculate the missed gain on profitable groups whose
estimated net gain is nonpositive and bound how much an upward
target-query error can reduce this missed gain. Subtracting the CGC
loss bound from the WGC missed-gain bound gives the stated reward
comparison.

\noindent\textit{\textbf{Step 1. Identify the error left by the shared
correction.}}
By Step 1 of the proof for Theorem \ref{thm:cgc-finite}, the local error
$\widehat b_{Dk}+\delta_k$, conditional on $\mathcal F_k$, is
$N(0,r_{Z_k}^2)$. Conditional on $\mathcal F_k$ and
the assignments in group $k$, subtracting from each observation the
mean for users with the same treatment status, $\bar R_{k,D_{k,i}}$,
projects the vector of $N$ Gaussian errors onto the residual space of
dimension $N-2$. The local error depends only on the complementary
projection onto the span of the treatment and control indicators.
These orthogonal Gaussian components are independent. The sum of
squared deviations from the corresponding treatment or control mean
and the \hyperlink{app-local-variance}{local variance estimator}
therefore give, by Cochran's theorem \citep{cochran1934},
\begin{equation}
\begin{aligned}
 \frac{(N-2)\widehat r_k^2}{r_{Z_k}^2}
 &=\frac{1}{\sigma_{R,Z_k}^2}
   \sum_{d=0}^1\sum_{i:D_{k,i}=d}
   (R_{k,i}-\bar R_{k,d})^2,\\
 \frac{(N-2)\widehat r_k^2}{r_{Z_k}^2}
 \,\bigg|\,\mathcal F_k
 &\sim\chi^2_{N-2},
 \qquad
 \widehat r_k^2\ \perp\ (\widehat b_{Dk}+\delta_k)
 \mid\mathcal F_k.
\end{aligned}
\label{eq:small-local-error-law}
\end{equation}
The joint law depends on the population of group $k$ only through $Z_k$
and is the same for every balanced assignment. Conditional on
$\boldsymbol Z$, the pairs
$(\widehat b_{Dk}+\delta_k,\widehat r_k^2)$ are thus independent across
groups and independent of the groups' true gains and biases.

Recall that $P=\Psi\Psi^\dagger$ projects onto the column space of
$\Psi$. Each column of $\Psi$ lies in that space, so $P\Psi=\Psi$ even
when $\Psi$ is rank deficient. Since row $k'$ of $\Psi$ is
$\psi_{k'}^\top$, row $k$ of this matrix identity gives
\[
 \sum_{k'=1}^K p_{k,k'}\psi_{k'}^\top=\psi_k^\top.
\]
Multiplying the row identity on the right by $a$ therefore gives
\[
 \sum_{k'=1}^K p_{k,k'}\psi_{k'}^T a
 =\left(\sum_{k'=1}^K p_{k,k'}\psi_{k'}^\top\right)a
 =\psi_k^T a.
\]
Thus, in the difference between $\delta_k$ and the pooled bias
$\sum_{k'=1}^K p_{k,k'}\delta_{k'}$, the conditional means contribute
$\psi_k^T a-\sum_{k'=1}^K p_{k,k'}\psi_{k'}^T a=0$. Only the
deviations of the biases from their conditional means remain in this
difference. Adding and subtracting the pooled bias in
Equation~\eqref{eq:balanced-pooled-contrast} gives
\begin{equation}
\begin{aligned}
 \delta_k+\psi_k^\top\widehat b
 &=\delta_k-\sum_{k'=1}^K p_{k,k'}\delta_{k'}
   +\sum_{k'=1}^K p_{k,k'}(\widehat b_{Dk'}+\delta_{k'})\\
 &=\sum_{k'=1}^K
   \bigl(\mathbf 1\{k'=k\}-p_{k,k'}\bigr)
   (\delta_{k'}-\psi_{k'}^T a)
   +\sum_{k'=1}^K p_{k,k'}(\widehat b_{Dk'}+\delta_{k'}).
\end{aligned}
\label{eq:small-projected-errors}
\end{equation}
In the first sum the centered biases are independent Gaussian variables
given $\boldsymbol Z$, and they are independent of $\Delta_k$ by
Assumptions~\ref{as:cgc-design} and~\ref{as:cgc-bias}. The second
sum contains independent Gaussian sampling errors, independent of all
of those biases and of $\Delta_k$. Hence, given $\boldsymbol Z$ and
$\Delta_k$, the error in Equation~\eqref{eq:small-projected-errors} is
centered Gaussian. By conditional independence, all cross-covariances
vanish. The centered bias in group $k'$ has variance
$\sigma_{\delta,Z_{k'}}^2$, and its local sampling error has variance
$r_{Z_{k'}}^2$. Weighting each variance by the square of its coefficient
in Equation~\eqref{eq:small-projected-errors} gives
\[
 \Var\!\left(
   \delta_k+\psi_k^\top\widehat b
   \,\middle|\,\boldsymbol Z,\Delta_k
 \right)
 =
 \sum_{k'=1}^K
 \bigl(\mathbf 1\{k'=k\}-p_{k,k'}\bigr)^2
 \sigma_{\delta,Z_{k'}}^2
 +
 \underbrace{\sum_{k'=1}^K p_{k,k'}^2r_{Z_{k'}}^2}_{q_k}.
\]
Since the error is independent of $\Delta_k$ conditional on
$\boldsymbol Z$, the same expression gives its variance conditional on
$\boldsymbol Z$ alone.

The proof of Lemma~\ref{lem:pooled-calibration-margin} shows that
$\E[\widehat V_K^{\rm cal}(Z_k)\mid\mathcal F_{1:K}]=q_k$.
The group population information $\mathcal F_{1:K}$ determines
$\boldsymbol Z$, and $\boldsymbol Z$ in turn determines all the weights
$p_{k,k'}$ and variances $r_{Z_{k'}}^2$ in $q_k$. Thus, by iterated
expectation,
\[
 \E\!\left[\widehat V_K^{\rm cal}(Z_k)\mid\boldsymbol Z\right]
 =
 \E\!\left[
   \E\!\left[\widehat V_K^{\rm cal}(Z_k)\mid\mathcal F_{1:K}\right]
   \,\middle|\,\boldsymbol Z
 \right]
 =\E[q_k\mid\boldsymbol Z]
 =q_k.
\]

\noindent\textit{\textbf{Step 2. Bound the two losses and compare
rewards.}}
Use the target error $u_k$ from Appendix~\ref{app:cgc-finite}, Step~1,
and the loss $\ell_k^H=\Delta_k^+-\Delta_k A_k^H$. The two estimated net gains are
\[
\begin{aligned}
 \widehat\tau_k^{\rm CGC}-\tau_{\min}
 &=\Delta_k+(\delta_k+\psi_k^\top\widehat b)+u_k,\\
 \widehat\tau_k^{\rm WGC}-\tau_{\min}
 &=\Delta_k+(\widehat b_{Dk}+\delta_k)+u_k.
\end{aligned}
\]
If CGC leaves group $k$ untargeted when $\Delta_k>0$, its estimated net
gain is at most $z_{1-\alpha/2}\widehat\se_k^{\rm CGC}$. Moving the two
errors to the other side bounds its loss $\Delta_k$ by the margin plus
the negative parts of those errors. If CGC targets group $k$ when
$\Delta_k<0$, its estimated net gain exceeds a nonnegative margin, so
the positive parts bound its loss $-\Delta_k$. The loss is zero in all
remaining cases. Together these observations give the pointwise bound
\[
\begin{aligned}
 \ell_k^{\rm CGC}\le{}&
 \mathbf 1\{\Delta_k>0\}
 \bigl[(\delta_k+\psi_k^\top\widehat b)^-+u_k^-\bigr]
 +\mathbf 1\{\Delta_k<0\}
 \bigl[(\delta_k+\psi_k^\top\widehat b)^++u_k^+\bigr]
 +z_{1-\alpha/2}\widehat\se_k^{\rm CGC}.
\end{aligned}
\]
For a centered $N(0,\sigma^2)$ variable, either one-sided part has mean
$\sigma\int_0^\infty t e^{-t^2/2}\,dt/\sqrt{2\pi}
=\sigma/\sqrt{2\pi}$. Apply this identity to
Equation~\eqref{eq:small-projected-errors} conditional on
$\boldsymbol Z$ and $\Delta_k$. Only one of the two signs of $\Delta_k$
can contribute. For the target error, fixing $\mathcal F_{1:K}$ also
fixes the sign. Independence across group blocks implies that the
conditional law of $u_k$ given $\mathcal F_{1:K}$ is its law given
$\mathcal F_k$. Equation~\eqref{eq:app-finite-query-moments} therefore
bounds either conditional one-sided mean by $s/(2\sqrt J)$. Finally,
from \eqref{eq:balanced-rollout-se} and concavity of the square root,
\[
 \E[\widehat\se_k^{\rm CGC}\mid\boldsymbol Z]
 \le
 \sqrt{
   \E[\widehat V_k^{\rm LLM}\mid\boldsymbol Z]
   +\E[\widehat V_K^{\rm cal}(Z_k)\mid\boldsymbol Z]
 }
 \le\sqrt{s^2/J+q_k}.
\]
The last bound uses the unbiased target variance estimate from
Appendix~\ref{app:cgc-finite}, Step~1, and the last display in Step~1
above. Averaging the pointwise bound therefore gives
\begin{equation}
 \E[\ell_k^{\rm CGC}\mid\boldsymbol Z]
 \le
 \sqrt{
   \frac{\Var(\delta_k+\psi_k^\top\widehat b\mid\boldsymbol Z)}
        {2\pi}
 }
 +\frac{s}{2\sqrt J}
 +z_{1-\alpha/2}\sqrt{s^2/J+q_k}.
 \label{eq:small-cgc-bound}
\end{equation}

To bound WGC's missed gain, condition first on the group populations
$\mathcal F_{1:K}$ and the realized target error $u_k$. This fixes
$\Delta_k$. Under the independent target and calibration sampling used
in Equation~\eqref{eq:balanced-rollout-se}, the local calibration error
$\widehat b_{Dk}+\delta_k$ still has the $N(0,r_{Z_k}^2)$ distribution
derived in Step~1. WGC's decision threshold is nonnegative. Thus, when
$\Delta_k>0$, WGC forgoes the gain $\Delta_k$ whenever its estimated
net gain $\Delta_k+u_k+(\widehat b_{Dk}+\delta_k)$ is nonpositive.
The conditional probability of this event is
$\Phi(-(\Delta_k+u_k)/r_{Z_k})$. For $\Delta_k\le0$, the missed
profitable gain is zero. Together these observations give
\[
 \E\!\left[\Delta_k^+(1-A_k^{\rm WGC})\mid\mathcal F_{1:K},u_k\right]
 \ge \Delta_k^+\Phi\!\left(-\frac{\Delta_k+u_k}{r_{Z_k}}\right).
\]

When $u_k=0$, the right-hand side is the contribution of group $k$ to
the benchmark before weighting and averaging. For a profitable group,
a negative target error increases the probability of a nonpositive
estimate. To bound the effect of a positive target error, take
$\Delta_k>0$ and put $x=\Delta_k/r_{Z_k}$. For $u_k>0$, the standard
normal density $\phi$ is decreasing on the interval of integration, so
\[
\begin{aligned}
 \Delta_k\!\left[\Phi(-x)-\Phi\!\left(-x-\frac{u_k}{r_{Z_k}}\right)\right]
 &=\Delta_k\int_x^{x+u_k/r_{Z_k}}\phi(t)\,dt\\
 &\le x\phi(x)u_k\le u_k,
\end{aligned}
\]
where $\sup_{x\ge0}x\phi(x)=1/\sqrt{2\pi e}<1$. Thus the decrease
in the benchmark contribution is at most $u_k^+=\max\{u_k,0\}$.
Conditional on $\mathcal F_{1:K}$, the target error is centered and
has variance at most $s^2/J$. Consequently,
\[
 \E[u_k^+\mid\mathcal F_{1:K}]
 =\tfrac12\E[|u_k|\mid\mathcal F_{1:K}]
 \le\tfrac12\sqrt{\E[u_k^2\mid\mathcal F_{1:K}]}
 \le\frac{s}{2\sqrt J}.
\]
Averaging over $u_k$ now gives
\[
 \E\!\left[\Delta_k^+(1-A_k^{\rm WGC})\mid\mathcal F_{1:K}\right]
 \ge \Delta_k^+\Phi\!\left(-\frac{\Delta_k}{r_{Z_k}}\right)
     -\frac{s}{2\sqrt J}.
\]

To obtain the bound for the firm's observed groups, take the
conditional expectation given $\boldsymbol Z$ and sum with weights
$w_k$. The weights are fixed given $\boldsymbol Z$ and sum to one, so
the deduction remains $s/(2\sqrt J)$. Substituting
$r_{Z_k}=2\sigma_{R,Z_k}/\sqrt N$ gives
\[
\begin{aligned}
 \E\!\left[\sum_{k=1}^K w_k\Delta_k^+(1-A_k^{\rm WGC})
            \,\middle|\,\boldsymbol Z\right]
 &\ge \E\!\left[\sum_{k=1}^K w_k\Delta_k^+
       \Phi\!\left(-\frac{\sqrt N\,\Delta_k}{2\sigma_{R,Z_k}}\right)
       \,\middle|\,\boldsymbol Z\right]-\frac{s}{2\sqrt J}\\
 &=B_N(\boldsymbol Z)-\frac{s}{2\sqrt J}.
\end{aligned}
\]
Since $\ell_k^{\rm WGC}\ge\Delta_k^+(1-A_k^{\rm WGC})$ for every
group, this also bounds WGC's conditional expected total loss from below.

In each group, subtracting CGC's loss from WGC's loss cancels the
common oracle gain $\Delta_k^+$. Taking the weighted conditional
expectation gives
\begin{equation}
 \E\!\left[
   \Pi_K(\widehat{\mathcal A}_{\rm CGC})
   -\Pi_K(\widehat{\mathcal A}_{\rm WGC})
   \,\middle|\,\boldsymbol Z
 \right]
 =
 \sum_{k=1}^K w_k\,
 \E[\ell_k^{\rm WGC}-\ell_k^{\rm CGC}\mid\boldsymbol Z].
 \label{eq:small-loss-difference}
\end{equation}
Substituting $B_N(\boldsymbol Z)-s/(2\sqrt J)$ for the WGC lower bound
and subtracting the weighted sum of the CGC upper bounds in
Equation~\eqref{eq:small-cgc-bound} yields
Equation~\eqref{eq:finite-portfolio-gain}. A positive right-hand side
therefore gives CGC a higher conditional expected total targeting reward.
\Halmos

\section{Prompting the LLM with Search Characteristics}
\label{sec:expedia-prompts}

In this subsection, we describe how we prompt the two LLMs to predict
the probability that the hotel in the first position is booked. Both
models receive the system message below. The user message specifies
the search scenario and the ranking the model is asked to evaluate.
For a labeled search, we provide the ranking actually shown. For a
target pair, we query the same scenario twice, once under normal
ranking and once under randomized ranking. Subtracting the predicted
booking probability under randomized ranking from the prediction under
personalized ranking gives the paired contrast $U_{k,j}$ in
Equation~\eqref{eq:target-contrast}. Within a given scenario and
ranking, every search receives the same prompt. The prompt provides
neither the observed booking outcome nor the historical booking rate.

\begin{tcolorbox}[breakable,title={System message},colback=promptbackground,
  colframe=promptborder,colbacktitle=promptborder,coltitle=promptheading,
  fonttitle=\bfseries,fontupper=\small,left=7pt,right=7pt,top=5pt,bottom=5pt]
You are estimating booking probabilities for an Expedia hotel-search
experiment. In each query, the user will give you the three search
characteristics defining one experiment group, its numerical vector
$Z_k$, and the ranking condition to evaluate. Estimate the probability
that a search in this group ends with a booking of the hotel displayed
in position 1 under the assigned ranking condition.
\par\smallskip
Each experiment group is defined by a combination of three search characteristics:\par
- Requested length of stay: 1 night, 2--3 nights, or 4 or more nights.\par
- Booking window, measured in days from search to check-in: 0--7 days, 8--30 days, or 31 or more days.\par
- Whether the search request includes children: no or yes.
\par\smallskip
These combinations define 18 experiment groups. Each group is represented
by a five-element binary vector $Z_k$. The five elements indicate, in order:
\par\smallskip
1. Requested stay of 2--3 nights.\par
2. Requested stay of 4 or more nights.\par
3. Booking window of 8--30 days.\par
4. Booking window of 31 or more days.\par
5. Children included in the search request.
\par\smallskip
Each element equals 1 if the corresponding statement is true and 0
otherwise. The following table gives the exact $Z_k$ for every experiment group.
\par\smallskip
\begin{center}
\small
\begin{tabular}{@{}llll@{}}
\toprule
Length of stay & Booking window & Children included & $Z_k$ \\
\midrule
1 night & 0--7 days & No & [0, 0, 0, 0, 0] \\
1 night & 0--7 days & Yes & [0, 0, 0, 0, 1] \\
1 night & 8--30 days & No & [0, 0, 1, 0, 0] \\
1 night & 8--30 days & Yes & [0, 0, 1, 0, 1] \\
1 night & 31+ days & No & [0, 0, 0, 1, 0] \\
1 night & 31+ days & Yes & [0, 0, 0, 1, 1] \\
2--3 nights & 0--7 days & No & [1, 0, 0, 0, 0] \\
2--3 nights & 0--7 days & Yes & [1, 0, 0, 0, 1] \\
2--3 nights & 8--30 days & No & [1, 0, 1, 0, 0] \\
2--3 nights & 8--30 days & Yes & [1, 0, 1, 0, 1] \\
2--3 nights & 31+ days & No & [1, 0, 0, 1, 0] \\
2--3 nights & 31+ days & Yes & [1, 0, 0, 1, 1] \\
4+ nights & 0--7 days & No & [0, 1, 0, 0, 0] \\
4+ nights & 0--7 days & Yes & [0, 1, 0, 0, 1] \\
4+ nights & 8--30 days & No & [0, 1, 1, 0, 0] \\
4+ nights & 8--30 days & Yes & [0, 1, 1, 0, 1] \\
4+ nights & 31+ days & No & [0, 1, 0, 1, 0] \\
4+ nights & 31+ days & Yes & [0, 1, 0, 1, 1] \\
\bottomrule
\end{tabular}
\end{center}
\par\smallskip
For each query, use the row specified in the user message and return one
probability for that group under the assigned ranking condition.
\par\smallskip
The traveler submits the search request before the hotels are displayed.
Under personalized ranking, Expedia's usual algorithm orders the hotel results.
Under randomized ranking, the results are displayed in random order.
The ranking condition can change which hotel appears in position 1.
The search characteristics and $Z_k$ are the same under either condition.
\par\smallskip
Use all searches in the specified group under the assigned ranking
condition as the denominator. A search counts as 1 if the hotel
displayed in position 1 is booked. It counts as 0 if another hotel is
booked, no hotel is booked, or no hotel is recorded in position 1.
Average over traveler and hotel characteristics that are unspecified.
\par\smallskip
Return only a JSON object with one field named ``booking\_probability''.
Its value must be a finite number between 0 and 1.
\end{tcolorbox}

\begin{llmprompt}{User message for one scenario under personalized ranking}
Requested length of stay: 2--3 nights\par
Booking window: 8--30 days\par
Children included in the search request: Yes\par
$Z_k$: [1, 0, 1, 0, 1]\par
Assigned ranking: personalized ranking
\end{llmprompt}

For the other query in this target pair, only the last line changes
to ``Assigned ranking: Randomized ranking''. We read the model's
response from the field \textnormal{booking\_probability}.

\section{Synthetic Data Experiments with a Nonlinear LLM Response Model}
\label{sec:synthetic-nonlinear}

We examine whether pooling still improves targeting when the same
treatment-induced change in the underlying linear score has a smaller
effect on the LLM's mean prediction near the ends of the response scale. We repeat the two comparisons in
Section~\ref{sec:synthetic-linear}, first evaluating all four methods in
the baseline populations and then varying group sample size, response
noise, and the dispersion of group coefficients.

We retain the same group coefficients, participants, assignments, target
customers, and noise draws as in the corresponding linear simulation.
For a customer with covariate $X_{k,i}$ in group $k$, the LLM response
under assignment $d\in\{0,1\}$ is
\begin{equation}
    \widetilde Y_{k,i}(d)
    =8\tanh\!\left(
        \frac{a_{0k}+b_{0k}X_{k,i}+c_{0k}Z_k
              +(\tau_k+a_{1k}+c_{1k}Z_k)d}{8}
    \right)+\eta_{k,i}(d).
    \label{eq:nonlinear-link}
\end{equation}
Each query receives an independent noise draw after the transformation.
Treatment shifts the underlying score by $\tau_k+a_{1k}+c_{1k}Z_k$.
The response curve has slope at most one. A given shift changes the
prediction less when both scores lie far out in the same tail than when
they are near the center. Averaging over target customers and query
noise gives
\[
    \bigl|\tau_k+\delta_k\bigr|
    =\bigl|\E[U_{k,j}\mid\mathcal F_k]\bigr|
    \leq \bigl|\tau_k+a_{1k}+c_{1k}Z_k\bigr|.
\]
Even among groups with the same $Z_k$, the bias $\delta_k$ can therefore
depend on the true effect $\tau_k$. This extends the comparison beyond
the independence condition in Assumption~\ref{as:cgc-bias}(a). WGC and
CGC fit the same linear calibration functions as in
Section~\ref{sec:synthetic-linear}, and their decision thresholds include
the estimated variance of the fitted correction.

Table~\ref{tab:nonlinear-results} reports means over 500 replications
for each baseline population. We use $K=100$ equally weighted groups,
$N=10$ participants and $J=100$ target customers per group,
$\alpha=0.05$, and $\tau_{\min}=0$.

\begin{table}[!htbp]
\centering
\begin{threeparttable}
\small
\setlength{\tabcolsep}{5pt}
\begin{tabular}{@{}l rrrr @{\hspace{1.5em}} rrrr@{}}
\toprule
& \multicolumn{4}{c}{$\tau_0=1$}
& \multicolumn{4}{c}{$\tau_0=-1$} \\
\cmidrule(r){2-5}\cmidrule(l){6-9}
Method & OR & Dec. acc. & MAE & RMSE
       & OR & Dec. acc. & MAE & RMSE \\
\midrule
Only Human & 0.399 & 0.527 & 2.173 & 2.729
           & 0.297 & 0.693 & 2.172 & 2.730 \\
Only LLM   & 0.232 & 0.448 & 5.064 & 5.483
           & 0.151 & 0.657 & 4.388 & 4.839 \\
WGC        & 0.347 & 0.506 & 2.438 & 3.062
           & 0.252 & 0.684 & 2.444 & 3.074 \\
CGC        & \textbf{0.761} & \textbf{0.729} & \textbf{1.727} & \textbf{2.157}
           & \textbf{0.565} & \textbf{0.766} & \textbf{1.714} & \textbf{2.152} \\
\bottomrule
\end{tabular}
\caption{Targeting performance with nonlinear LLM responses}
\label{tab:nonlinear-results}
\end{threeparttable}
\end{table}

CGC earns the highest mean OR in both populations, capturing $76.1\%$
of the oracle reward when $\tau_0=1$ and $56.5\%$ when $\tau_0=-1$.
It also achieves the highest decision accuracy and the lowest MAE and
RMSE. WGC improves on Only LLM, but estimating each correction from ten
participants leaves it behind Only Human. Pooling those observations
across groups allows CGC to target a larger share of the profitable
groups than WGC in both populations.

Comparing Tables~\ref{tab:linear-results} and~\ref{tab:nonlinear-results}
shows why a more accurate effect estimate need not yield a higher
targeting reward. Under the nonlinear response, CGC has lower RMSE in
both populations, yet it earns a smaller share of the oracle reward.
Groups with the same $Z_k$ receive the same fitted treatment-effect
correction even when the LLM compresses their contrasts by different
amounts. In the matched simulations, CGC underestimates gains on
average among profitable groups and targets fewer of them than in the
linear design. Using the nonlinear effect estimates with each group's
decision margin from the linear design gives the same two mean ORs to
three decimal places.

Table~\ref{tab:nonlinear-local-precision} repeats the sensitivity analysis
in Table~\ref{tab:linear-local-precision} for $\tau_0=1$. The three
coefficient distributions have the same mean on the underlying score
scale. The nonlinear transformation allows the resulting mean
treatment-effect bias to change as the coefficients become more dispersed.

\begin{table}[!htbp]
\centering
\begin{threeparttable}
\small
\setlength{\tabcolsep}{4pt}
\begin{tabular}{@{}lc rrr rrr rrr@{}}
\toprule
& & \multicolumn{3}{c}{$N=10$}
  & \multicolumn{3}{c}{$N=50$}
  & \multicolumn{3}{c}{$N=100$} \\
\cmidrule(lr){3-5}\cmidrule(lr){6-8}\cmidrule(l){9-11}
$c_{0k},c_{1k}$ & SD
    & Only Human & WGC & CGC
    & Only Human & WGC & CGC
    & Only Human & WGC & CGC \\
\midrule
\multicolumn{11}{@{}l}{\textbf{Panel A.} True response standard deviation
$\sigma_\varepsilon$ (fixed $\sigma_\eta=2$)} \\
\addlinespace[2pt]
$U(0,1)$ & 4 & 0.399 & 0.347 & \textbf{0.761}
             & 0.786 & 0.733 & \textbf{0.795}
             & \textbf{0.884} & 0.844 & 0.793 \\
         & 5 & 0.306 & 0.280 & \textbf{0.750}
             & 0.695 & 0.649 & \textbf{0.792}
             & \textbf{0.827} & 0.791 & 0.791 \\
         & 6 & 0.244 & 0.228 & \textbf{0.735}
             & 0.607 & 0.573 & \textbf{0.787}
             & 0.763 & 0.730 & \textbf{0.788} \\
\addlinespace[3pt]
$U(-1,2)$ & 4 & 0.399 & 0.348 & \textbf{0.754}
              & \textbf{0.786} & 0.733 & 0.783
              & \textbf{0.884} & 0.844 & 0.779 \\
          & 5 & 0.306 & 0.280 & \textbf{0.743}
              & 0.695 & 0.649 & \textbf{0.780}
              & \textbf{0.827} & 0.791 & 0.778 \\
          & 6 & 0.244 & 0.228 & \textbf{0.728}
              & 0.607 & 0.573 & \textbf{0.776}
              & 0.763 & 0.731 & \textbf{0.775} \\
\addlinespace[3pt]
$U(-2,3)$ & 4 & 0.399 & 0.348 & \textbf{0.737}
              & \textbf{0.786} & 0.733 & 0.763
              & \textbf{0.884} & 0.844 & 0.759 \\
          & 5 & 0.306 & 0.280 & \textbf{0.725}
              & 0.695 & 0.649 & \textbf{0.760}
              & \textbf{0.827} & 0.790 & 0.757 \\
          & 6 & 0.244 & 0.227 & \textbf{0.714}
              & 0.607 & 0.573 & \textbf{0.757}
              & \textbf{0.763} & 0.731 & 0.755 \\
\midrule
\multicolumn{11}{@{}l}{\textbf{Panel B.} LLM response standard deviation
$\sigma_\eta$ (fixed $\sigma_\varepsilon=4$)} \\
\addlinespace[2pt]
$U(0,1)$ & 2 & 0.399 & 0.347 & \textbf{0.761}
             & 0.786 & 0.733 & \textbf{0.795}
             & \textbf{0.884} & 0.844 & 0.793 \\
         & 3 & 0.399 & 0.302 & \textbf{0.736}
             & \textbf{0.786} & 0.674 & 0.771
             & \textbf{0.884} & 0.799 & 0.768 \\
         & 4 & 0.399 & 0.255 & \textbf{0.707}
             & \textbf{0.786} & 0.609 & 0.741
             & \textbf{0.884} & 0.741 & 0.740 \\
\addlinespace[3pt]
$U(-1,2)$ & 2 & 0.399 & 0.348 & \textbf{0.754}
              & \textbf{0.786} & 0.733 & 0.783
              & \textbf{0.884} & 0.844 & 0.779 \\
          & 3 & 0.399 & 0.302 & \textbf{0.729}
              & \textbf{0.786} & 0.674 & 0.760
              & \textbf{0.884} & 0.799 & 0.757 \\
          & 4 & 0.399 & 0.255 & \textbf{0.699}
              & \textbf{0.786} & 0.609 & 0.732
              & \textbf{0.884} & 0.741 & 0.730 \\
\addlinespace[3pt]
$U(-2,3)$ & 2 & 0.399 & 0.348 & \textbf{0.737}
              & \textbf{0.786} & 0.733 & 0.763
              & \textbf{0.884} & 0.844 & 0.759 \\
          & 3 & 0.399 & 0.302 & \textbf{0.713}
              & \textbf{0.786} & 0.674 & 0.741
              & \textbf{0.884} & 0.799 & 0.737 \\
          & 4 & 0.399 & 0.255 & \textbf{0.684}
              & \textbf{0.786} & 0.609 & 0.715
              & \textbf{0.884} & 0.741 & 0.712 \\
\bottomrule
\end{tabular}
\caption{Mean OR by noise level, coefficient distribution, and sample
size with nonlinear LLM responses}
\label{tab:nonlinear-local-precision}
\begin{tablenotes}[flushleft]\footnotesize
\item $\sigma_\varepsilon$ and $\sigma_\eta$ are the standard deviations
of the human and LLM disturbances, respectively. Entries are means over
500 replications with $K=100$, $J=100$, and $\tau_0=1$.
\end{tablenotes}
\end{threeparttable}
\end{table}

As in Section~\ref{sec:synthetic-linear}, CGC earns the highest mean OR
in every setting with $N=10$, and Only Human gains more than CGC from
additional participants per group. The nonlinear response narrows the
range of settings in which pooling leads at larger $N$. In Panel~A, with
$N=100$ and the highest human noise level ($\sigma_\varepsilon=6$), CGC
leads across all three coefficient distributions in the linear design.
Under the nonlinear response it leads for the two narrower distributions,
and Only Human earns the highest mean OR for $U(-2,3)$.

In Panel~B at $N=50$, CGC earns the highest mean OR in six of the nine
linear settings. Under the nonlinear response it leads in just one, when
LLM noise is lowest ($\sigma_\eta=2$) and the coefficient range is
narrowest ($U(0,1)$). Only Human makes identical decisions on the matched
outcomes across the two designs. Repeated queries reduce sampling noise,
while compression persists in the mean response in
Equation~\eqref{eq:nonlinear-link}.
\end{APPENDICES}
\end{document}